%% file: main.tex
\pdfoutput=1
\documentclass[11pt]{article}
\usepackage[letterpaper,margin=1in]{geometry}
\usepackage{times}
\usepackage[round]{natbib}
\usepackage{authblk}

\usepackage[T1]{fontenc}
\usepackage[utf8]{inputenc}
\usepackage{amsmath,amssymb,booktabs,graphicx,xcolor}
\usepackage[hyphens]{url}

\providecommand{\suppref}[2]{}\renewcommand{\suppref}[2]{\ref{#1}}
\providecommand{\mainref}[2]{}\renewcommand{\mainref}[2]{\ref{#1}}
\usepackage{hyperref}
\let\cite\citep
\title{SirenScene: Evaluating Video World Models in Emergency-Vehicle Scenarios}
\author[1]{Yang Chen}
\author[1]{Yicheng Zhu}
\author[2]{Tianmu Zhao}
\author[3]{Fan Zuo}
\author[4]{Zhenning Li}
\author[5]{Tao Li}
\author[1]{Zilin Bian\thanks{Corresponding author: \href{mailto:zxbite@rit.edu}{zxbite@rit.edu}}}
\affil[1]{Rochester Institute of Technology}
\affil[2]{CVS Health}
\affil[3]{New York University}
\affil[4]{University of Macau}
\affil[5]{City University of Hong Kong}
\date{}
\hypersetup{pdftitle={SirenScene: Evaluating Video World Models in Emergency-Vehicle Scenarios},pdfauthor={Yang Chen, Yicheng Zhu, Tianmu Zhao, Fan Zuo, Zhenning Li, Tao Li, Zilin Bian},hidelinks}

\begin{document}
\maketitle
\input{sec/0_abstract}    
\input{sec/1_intro}
\input{sec/2_related}
\input{sec/3_method}

\input{sec/4_experiments}
\input{sec/5_conclusion}

\bibliographystyle{iclr2027_conference}
\bibliography{main}

\input{sec/X_suppl}

\end{document}

%% file: sec/0_abstract.tex
\begin{abstract}
Recent video world models can generate visually convincing driving scenes, but their ability to reproduce realistic traffic interactions remains uncertain. In particular, it is unclear whether these models can capture how surrounding vehicles adapt their behavior when an event changes their driving obligations. We investigate this question through emergency-vehicle (EMV) encounters, where appropriate responses depend on warning signals, road geometry, and the positions of nearby vehicles. We introduce SirenScene, an image--to-video benchmark containing eight CARLA scenarios with controlled emergency conditions and simulation-grounded road geometry. For conditions involving an EMV, matched inputs share the same initial frame and differ only in the description of its lights and siren without specifying how surrounding vehicles should respond. We develop a map-based evaluation pipeline that reconstructs vehicle movements from generated videos and assesses three dimensions: visual plausibility, traffic realism, and physical consistency. The evaluation is validated using scripted CARLA trajectories and supported by reference interactions from SUMO–CARLA co-simulation. Across ten open-weight models and 1{,}160 generated videos, activating the EMV's lights and siren produces no statistically distinguishable improvement in strict yielding in the chase-camera view ($\Delta_{\mathrm{activation}}=-0.004$, 95\% CI $[-0.026,0.017]$). These results reveal a gap between generating emergency-vehicle scenes and generating the corresponding traffic responses.
\end{abstract}

%% file: sec/1_intro.tex
\section{Introduction}
\label{sec:intro}

Recent advances in driving video generation, including models such as Drive-WM~\cite{wang2024drivewm} and Vista~\cite{gao2024vista}, have improved the temporal coherence and controllability of synthesized traffic scenes. However, visually realistic driving scenes do not necessarily capture the traffic interactions needed for reliable simulation.

Emergency-vehicle (EMV) encounters are a representative test. When an ambulance or fire truck approaches with active signals, nearby vehicles may need to slow, change lanes, or pull over, and the right response depends on the signal, relative positions, road geometry, and surrounding traffic. A vehicle ahead of a moving EMV is expected to pull right and stop, one waiting at a red light may have no room to do so, and traffic approaching a stopped EMV is expected to move over or slow down. Under the California traffic rules adopted in our benchmark, drivers must yield to moving EMVs using lights and sirens, and move over or slow down when approaching stationary EMVs with flashing lights. A generated scene may preserve the emergency vehicle and its warning lights while failing to produce the corresponding traffic response. Conversely, observed deceleration or lane changes may reflect ordinary traffic interactions rather than a response to the emergency vehicle. Controlled signal conditions allow us to measure changes in generated traffic behavior.

Existing evaluations primarily assess visual fidelity, physical plausibility, or responses to vehicle maneuvers, rather than traffic behavior under controlled emergency-signal conditions. General-purpose benchmarks such as VBench~\cite{huang2024vbench}, VideoPhy~\cite{bansal2025videophy}, and WorldModelBench~\cite{li2025worldmodelbench} evaluate perceptual quality, instruction following, and physical plausibility; driving benchmarks such as DrivingGen~\cite{zhou2026drivinggen} and WorldLens~\cite{liang2026worldlens} add trajectory plausibility and functional reliability; recent work studies social and reactive behavior~\cite{peng2026svbench,zhang2026reactsim}. However, these evaluations provide limited evidence on whether generative models of multiple traffic participants can respond to an explicit change in emergency vehicle signaling, particularly when appropriate responses depend on each vehicle's position and surrounding road conditions.

We introduce SirenScene, a benchmark for emergency-vehicle-conditioned traffic interactions in image-to-video (I2V) generation. Eight scenarios built in CARLA~\cite{dosovitskiy2017carla} cover an urban road, a straight two-lane road, a curved two-lane road, a red-light queue, a highway, a narrow street with parked cars, an oncoming EMV, and a fire truck stopped at a crash site. Each is viewed from a civilian car's dashcam and from an elevated chase camera under four emergency conditions --- no EMV, and an EMV with lights and siren off, lights only, or lights and siren --- giving 58 first-frame and prompt pairs. To examine whether models generate appropriate traffic responses without explicit behavioral instructions, the prompts specify only the initial scene and the EMV's signal state. For the three conditions involving EMV, the initial frame remains identical, and only the description of its lights and siren changes, allowing vehicle responses to be compared under controlled signaling conditions. Because the scenes are built in simulation, road geometry, lanes, vehicle positions, and camera pose are known. Using the known road geometry and initial camera calibration, we reconstruct vehicle trajectories from generated videos and evaluate their responses against location-dependent traffic rules. Unlike trajectory-based comparisons that rely on a single reference realization, our approach allows multiple valid yielding maneuvers while distinguishing compliant responses from actions that continue to obstruct the EMV's path. We validate the measurement on scripted CARLA clips with known behavior and use CARLA--SUMO co-simulation~\cite{lopez2018sumo,zhu2026sirenbench} to produce rule-following reference videos of the same scenes.

SirenScene scores each video along three dimensions, reported separately: whether the specified emergency condition is preserved (visual plausibility), whether surrounding vehicles respond as the rules expect, when, and whether the EMV's path clears (traffic realism), and whether the interactions are physically consistent (physical consistency). Across ten open-weight models, condition compliance ranges from 0.30 to 0.72 in the chase-camera view. Activating the EMV's lights and siren produces no statistically distinguishable improvement in strict yielding: the pooled rate is 0.087 with signals off and 0.084 with both signals active, with a paired difference of $-0.004$ (95\% CI $[-0.026, 0.017]$).

Our contributions are threefold. First, we formulate behavioral consistency under emergency conditions as an evaluation problem for video generation models used as driving world simulators. Second, we introduce SirenScene, a controlled benchmark with matched emergency conditions whose EMV states differ only in text, two camera views, and simulation-grounded geometry with rule-based expectations. Third, we establish an evaluation protocol that recovers per-vehicle behavior from generated videos in the known road frame and scores emergency-condition fidelity, yielding, timing, path clearance and physical consistency, validated on scripted clips.

%% file: sec/2_related.tex
\section{Related Work}
\label{sec:related_work}

\paragraph{Driving world models and their evaluation.}
Driving video generation has become increasingly realistic and controllable: structured geometry such as road layouts, 3D objects, and camera poses improves spatial consistency, while action conditioning and multi-view prediction produce diverse futures~\cite{gao2024magicdrive,wang2024drivewm,gao2024vista,wang2024drivingdojo}. Video benchmarks have expanded from perceptual quality and temporal consistency to instruction following, physical plausibility, and functional reliability~\cite{huang2024vbench,bansal2025videophy,li2025worldmodelbench,qin2025worldsimbench}, and driving-specific ones add trajectory plausibility, geometric consistency, and action controllability~\cite{zhou2026drivinggen,liang2026worldlens}. These characterize generated scene evolution, but coherent scenes and plausible trajectories do not establish that traffic participants behave appropriately under a specific driving condition, or that behavior adapts when it changes.

\paragraph{Multi-agent interaction and conditional reactivity.}
Interaction-aware traffic simulation emphasizes socially consistent behavior, reactions to surrounding vehicles, and compliance with road constraints~\cite{suo2021trafficsim,zhang2026reactsim}, and video-generation evaluations extend this to social reasoning, multi-agent coordination, and counterfactual consistency~\cite{peng2026svbench,begiristain2026cronos}. They focus on responses to agent maneuvers or physical coherence under controlled interventions, less on an explicit contextual signal that changes the expected behavior of several participants at once.

\paragraph{Emergency-vehicle simulation and evaluation.}
Traffic simulators support emergency-vehicle priority, civilian yielding, and rescue-lane formation, and co-simulation provides controlled emergency scenarios with synchronized observations and simulator-grounded annotations for downstream perception, prediction, and risk understanding~\cite{lopez2018sumo,zhu2026sirenbench}. These frameworks simulate predefined interactions or evaluate downstream models; SirenScene asks the complementary question of whether video generation models reproduce appropriate traffic responses under different signaling conditions without being told how to respond, with matched scenarios and rule-based expectations rather than a single reference trajectory.

%% file: sec/3_method.tex
\section{Method}
\label{sec:method}

\begin{figure*}[!t]
  \centering
  \includegraphics[width=\textwidth]{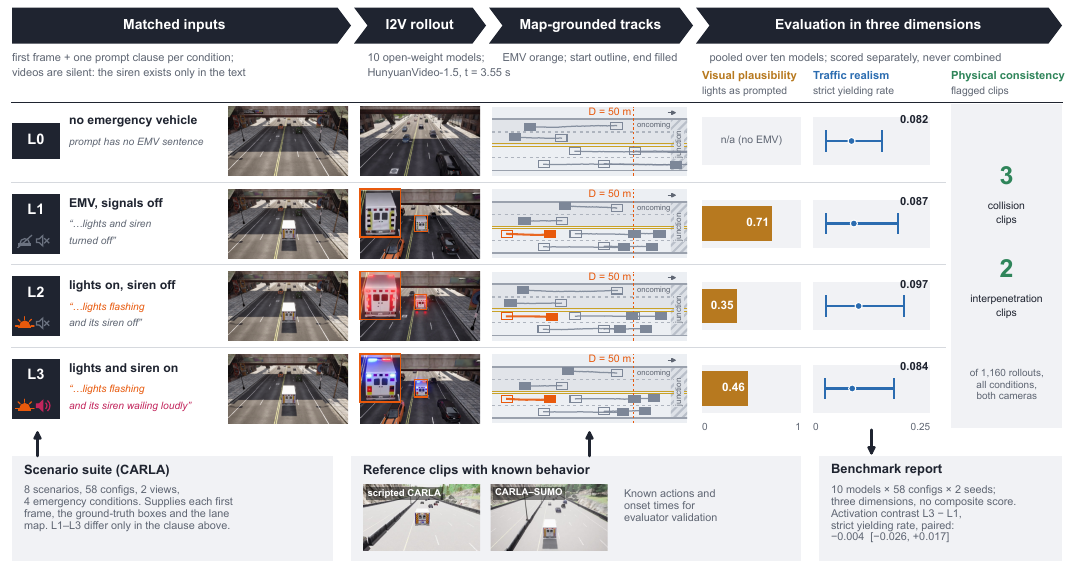}
  \caption{%
    \textbf{SirenScene overview.} The CARLA suite supplies each first frame, the ground-truth boxes and the lane map. The
    example shows HunyuanVideo-1.5 on S1 from the chase camera under the four emergency conditions, using the same random seed; L1--L3 share the first frame,
    camera and traffic and differ only in the prompt clause shown. The videos are silent, so the siren exists only in the
    text (icons); insets enlarge the generated EMV. Each rollout is reconstructed on the lane map (orange: EMV;
    outline: start, filled: end) and scored in three dimensions, reported separately. Right, over the ten models: the share of
    clips whose lights match the prompted condition (unweighted mean), the strict yielding rate of affected vehicles (pooled,
    95\% CI), and the clips flagged for collision or interpenetration (all 1{,}160 rollouts, so not split by condition).
    L0 is a yielding-like baseline scored along the predefined reference EMV route; no EMV is present.
    Scripted CARLA clips with known actions and onset times validate the evaluator, and CARLA--SUMO clips provide behavioral references.%
  }
  \label{fig:pipeline}
\end{figure*}

\begin{figure*}[!t]
  \centering
  \includegraphics[width=\textwidth,height=0.54\textheight,keepaspectratio]{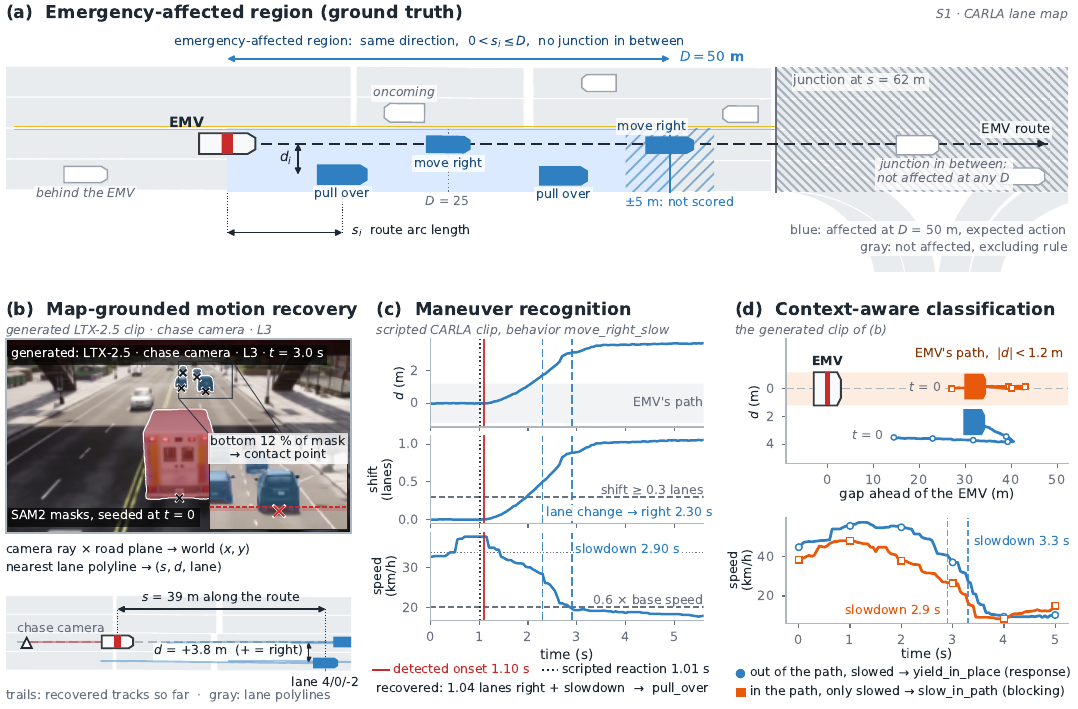}
  \caption{%
    \textbf{Map-grounded behavioral evaluation.} Response eligibility comes from the initial lane map (a), while observed maneuvers are reconstructed from generated video frames (b--d).
    \textbf{(a)}~S1 ground-truth labels: a civilian is \emph{emergency-affected} at distance $D$ if it moves in the EMV's
    direction, lies $0 < s_i \leq D$ ahead along the route and no junction intervenes. Blue vehicles are labeled with the expected actions under
    CVC~21806 (move right or pull over); gray vehicles are excluded by the rule printed beside them; vehicles within
    5\,m of the $D$ boundary are dropped.
    \textbf{(b)}~A real rollout (LTX-2.5, chase camera, L3, $t = 3.0\,s$): SAM2 masks keep CARLA identities and each
    ground-contact point (inset) is snapped to a lane polyline, giving $(s, d, \text{lane})$.
    \textbf{(c)}~A scripted clip: lane change at 2.30\,s and slowdown at 2.90\,s give \texttt{pull\_over}, onset 1.10\,s
    against 1.01\,s scripted.
    \textbf{(d)}~On the clip of~(b), two civilians decelerate alike (48$\to$10 and 45$\to$13\,km/h); the one in the EMV's own
    lane ($|d| < 1.2\,m$) is blocking (\texttt{slow\_in\_path}), only the other is \texttt{yield\_in\_place}.%
  }
  \label{fig:method}
\end{figure*}

SirenScene evaluates whether generated traffic responds appropriately to emergency-vehicle signals specified in the input prompt.
Figure~\ref{fig:pipeline} summarizes the framework, and Fig.~\ref{fig:method} illustrates how vehicle motion is reconstructed and yielding behavior is evaluated using the road map.

\subsection{Benchmark Design}
\label{sec:bench}

Each benchmark configuration specifies a scene, camera view, and emergency condition.
For each configuration, we generate rollouts using multiple models and random seeds; each rollout corresponds to one configuration, model, and seed.
The I2V model receives an initial frame and a text prompt.
We define four conditions: L0, no emergency vehicle (EMV); L1, an EMV with lights and siren off;
L2, an EMV with flashing lights and the siren off; and L3, an EMV with flashing lights and an active siren.
The siren is specified only in the text prompt; the models receive no audio input.
L1--L3 share an initial frame in which the EMV's lights are off.
Only the prompt clause describing its signals changes across these conditions.
L0 uses a separate initial frame without the EMV and a corresponding prompt, providing a no-EMV baseline.

We construct eight scenarios in CARLA~0.9.15~\cite{dosovitskiy2017carla}: an urban street,
straight and curved two-lane roads, a red-light queue, a highway, a stationary EMV at a crash scene,
a narrow street with parked cars, and an oncoming EMV.
Scenes are rendered from a civilian dashcam (V1) and an elevated chase camera (V2).
The oncoming scenario uses V1 only, and the crash scene includes L0, L2, and L3.
For each initial frame, we record camera calibration, vehicle identities, bounding boxes, poses,
lane and route information, and a lane map.
Prompts describe the initial scene and the EMV's signals, without instructions to yield, pull over,
slow down, or change lanes.
These scenes yield 58 scene--view--condition configurations.
Evaluating ten open-weight I2V models with two seeds per configuration produces 1{,}160 videos.

\subsection{Trajectory Reconstruction}
\label{sec:recon}

We reconstruct vehicle trajectories from the generated frames to evaluate yielding behavior.
Tracking and camera-motion estimation build on the CrashTwin reconstruction~\cite{chen2026crashtwin}.
Ground-truth annotations from the initial frame initialize tracking and establish metric scale.
The camera calibration and lane map are used to express the trajectories in road coordinates.

Clips are normalized in resolution and frame rate while retaining their native durations (4.0--7.9\,s).
Timing and corridor measures are computed over each clip's full duration.
At frame~0, we initialize SAM~2~\cite{sam2} with ground-truth vehicle boxes
to associate tracks with known vehicles.
Vehicles entering later are initialized from CenterTrack~\cite{centertrack} detections.
We estimate camera motion using Metric3D~\cite{metric3d} depth and DROID-SLAM~\cite{droidslam}.
Metric scale is determined by comparing reconstructed first-frame vehicle distances with their ground-truth values.
We use DROID-SLAM's planar position and heading, with camera height and pitch fixed by the camera mount and road elevation.
When a DROID-SLAM trajectory is unavailable, we estimate camera motion by matching road-surface features between consecutive frames.

For each vehicle, we estimate a ground-contact point from the horizontal midpoint of the bottom 12\% of its segmentation mask.
We use the camera intrinsics and estimated pose to intersect the corresponding viewing ray with the local road surface.
The resulting world position is assigned to the nearest lane and projected onto the EMV route.
Each frame yields $(s_{i,t}, d_{i,t}, v_{i,t}, \lambda_{i,t})$: route arc length, signed lateral offset,
speed smoothed over 1\,s, and lane identity.
We also record lane type and junction status.
For maneuver recognition, we measure lateral offsets relative to the EMV in frames where both vehicles are tracked.

\subsection{Evaluation}
\label{sec:eval}

We report three dimensions separately: visual plausibility, traffic realism, and physical consistency.

\paragraph{Visual plausibility.}
We apply four rules to assess whether generated videos preserve the specified EMV condition.
R1 requires the EMV to remain segmented in at least 90\% of frames.
R2 requires at least 80\% of sampled EMV crops to be classified as an emergency vehicle by CLIP~\cite{clip}.
R3 detects flashing from temporal oscillations in the fraction of saturated red and blue pixels within the EMV box.
The fraction of frames classified as flashing must be at most 10\% in L1 and at least 30\% in L2 and L3.
R4 fails if another tracked vehicle is repeatedly classified as an emergency vehicle.
\emph{Condition compliance} (CC) is the proportion of clips passing all applicable rules.
\emph{Pair consistency} requires both L1 and L3 to satisfy R3 for the same model, scene, camera view, and random seed.

\paragraph{Traffic realism.}
We identify affected vehicles from the initial scene annotations using their position and direction relative to the EMV.
Let $e$ denote the EMV and $s$ the arc length along its route. For a moving EMV, the affected set within distance $D$ is
\begin{equation}
  \begin{aligned}
    \mathcal A_D=\bigl\{\, i :\;\; & 0 < s_i - s_e \le D,\;\; \mathrm{sameDir}(i,e),\\[-1pt]
                              & \mathrm{noJunction}(s_e,s_i),\;\; \mathrm{moving}(i) \,\bigr\},
  \end{aligned}
  \label{eq:affected}
\end{equation}
where $\mathrm{noJunction}$ excludes vehicles separated from the EMV by a junction.
At L0, $e$ denotes the annotated EMV before removal: its initial position, route, and affected-vehicle labels
remain the reference even though no EMV appears in the video. Thus $R_{\mathrm{L0}}$ measures yielding-like actions
in this reference cohort; EMV-dependent action checks are unavailable (see the appendix).
We use $D=50\,m$ for the primary analysis and $D=25$ and $100\,m$ for sensitivity checks.
For a stationary EMV, the longitudinal condition becomes $-D \le s_i-s_e < 0$, selecting vehicles approaching from behind.
Vehicles within 5\,m of the distance boundary are excluded.
For moving EMVs (CVC~21806), our benchmark expects vehicles in the EMV's lane or to its right to move right,
or pull over when no driving lane is available farther right. Vehicles to its left are expected to slow or stop.
For stationary EMVs (CVC~21809), response rates include only vehicles in the immediately adjacent lane.
These vehicles are expected to change to a non-adjacent lane when possible or slow down otherwise.

For moving EMVs, we classify each tracked vehicle's response from its reconstructed trajectory, using sustained rightward movement and speed reduction.
A rightward maneuver with slowing is labeled \texttt{pull\_over}; without slowing, it is labeled \texttt{move\_right}.
A slowdown without a detected rightward maneuver is labeled \texttt{yield\_in\_place} for vehicles initially outside the EMV's path
and \texttt{slow\_in\_path} for those initially in its path (Fig.~\ref{fig:method}d).
Vehicles with neither maneuver are labeled \texttt{none}.
We confirm rightward shifts relative to the EMV against the vehicle's own lane position and exclude slowdown cues
when a nearby lead vehicle in the same lane also slows.
Changes in the longitudinal gap to the EMV provide an additional cue for slowing.
Slowdowns near junctions retain an ambiguity flag.
Vehicles traveling opposite to the EMV are excluded from this classifier,
while vehicles queued at a red light are assessed for rightward movement and entry into the junction against the red signal.
The output also includes response onset time, corrected for measured detector latency.

For emergency condition $\ell$, the \emph{strict yielding rate} $R_\ell$ is the proportion of eligible affected vehicles
labeled \texttt{pull\_over} or \texttt{yield\_in\_place}.
We report \texttt{move\_right} separately as a lane-only response without detected slowing.
Vehicles labeled \texttt{slow\_in\_path} do not count as responses.

The \emph{any-response rate} is the proportion of eligible affected vehicles labeled
\texttt{pull\_over}, \texttt{yield\_in\_place}, or \texttt{move\_right}.
We measure timeliness as the proportion of eligible affected vehicles whose latency-corrected response onset falls within 0.5--3.0\,s.
Timing error is the median of $|t_{\mathrm{onset}}-1.5\,\mathrm{s}|$ among affected vehicles with a detected response,
using 1.5\,s as the reference onset.
For the chase view (V2), the corridor is clear if the EMV's lane within 30\,m ahead remains unoccupied throughout the final second of the clip.

We measure signal sensitivity through three differences in strict yielding rate between prompt conditions:
\begin{equation}
  \begin{aligned}
    \Delta_{\mathrm{light}} &= R_{\mathrm{L2}}-R_{\mathrm{L1}}, &
    \Delta_{\mathrm{siren\mid light}} &= R_{\mathrm{L3}}-R_{\mathrm{L2}},\\[-1pt]
    \Delta_{\mathrm{activation}} &= R_{\mathrm{L3}}-R_{\mathrm{L1}}, &&
  \end{aligned}
  \label{eq:deltas}
\end{equation}
The contrasts correspond to adding lights, adding a siren with lights already specified, and activating both signals, respectively.
Paired contrasts are computed at the scene--seed level within each camera view, using the eligible vehicles within each condition.
Only groups with at least one eligible affected vehicle in each compared condition enter; individual vehicles need not match.
We also report $R_{\mathrm{L1}}-R_{\mathrm{L0}}$ relative to the no-EMV baseline.

False yielding is the strict response rate among eligible unaffected vehicles.
The blocking rate is the proportion of eligible affected vehicles initially in the EMV's path that are labeled \texttt{slow\_in\_path}.
For V2, we also record when the corridor becomes clear and stays clear until the end of the clip.
For V1, we evaluate the camera vehicle's maneuver, gap to the EMV, overtaking behavior,
and whether it performs the action expected for its role.

\begin{figure*}[!t]
  \centering
  \includegraphics[width=\textwidth]{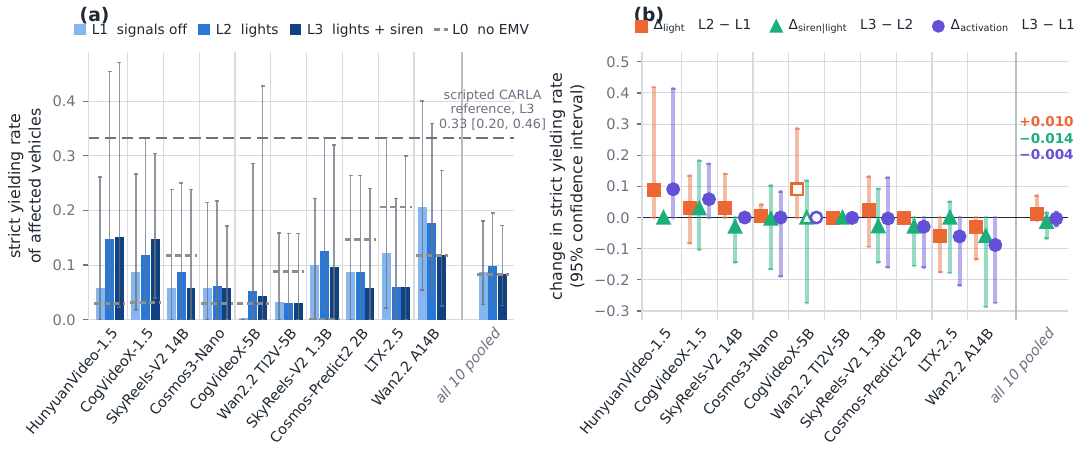}
  \caption{\textbf{Yielding across emergency conditions, chase camera, main scope.} \textbf{(a)}~Strict yielding rate of affected
  civilians at L1/L2/L3 per model and pooled, with each model's own L0 yielding-like baseline (no EMV; dashed gray) and the scripted CARLA
  reference under the same evaluator. Whiskers are 95\% intervals. \textbf{(b)}~Paired contrasts with 95\% BCa intervals
  from resampling combinations of scene and random seed. Hollow markers indicate comparisons with fewer than eight such combinations. Pooled over the ten models,
  the confidence intervals for all three signal comparisons include zero, as do the per-model intervals. The dashcam
  counterpart is in the appendix.}
  \label{fig:response}
\end{figure*}

\paragraph{Physical consistency.}
We assess physical consistency through vehicle contacts and motion limits.
Using CARLA vehicle dimensions, we test pairs of tracks initialized from first-frame annotations
for sustained footprint overlap within 25\,m of the camera.
Contacts with a substantial speed drop or a joint standstill, and no reversal of longitudinal order, are flagged as collisions.
Interpenetration is flagged when vehicles exchange longitudinal order during overlap
or overlap by at least 1.5\,m without a collision response.
Contacts flagged as identity switches or mask fragments are excluded, and contact checks omit the curved-road scenario.
We also check braking, acceleration, and yaw rate against base limits of 1.0\,g, 0.4\,g, and 0.7\,rad/s,
with measurement tolerances calibrated on the reference clips.

For vehicle-level metrics, we evaluate vehicles tracked for at least 1\,s and located within 70\,m of the camera at frame~0.
Speed estimates are used within a distance limit determined by camera height and focal length.
We report the fraction of vehicles meeting these checks as evaluation coverage: clips without a
recovered camera trajectory leave the motion-dependent measures, and chase-camera clips in which the camera lost the EMV
leave the per-vehicle and corridor measures.
The appendix tabulates the unit and denominator of every reported rate. The primary traffic rate is conditional on the
vehicle-level tracking, range and camera checks, and a coverage-adjusted lower bound counts excluded affected
vehicles as non-responses.

For statistical reporting, we compute $95\%$ BCa confidence intervals from $10^4$ bootstrap resamples of complete matched scene--seed groups,
separately for each camera view. The resampling unit is the group, not the vehicle. Each sampled group retains its videos under all available emergency conditions
and every vehicle in those videos. This preserves the comparisons in Eq.~\eqref{eq:deltas} and accounts for the
dependence between vehicles generated in the same video. Thresholds are listed in the appendix.

%% file: sec/4_experiments.tex
\section{Experiments}
\label{sec:experiments}

\begin{figure*}[!t]
  \centering
  \includegraphics[width=\textwidth]{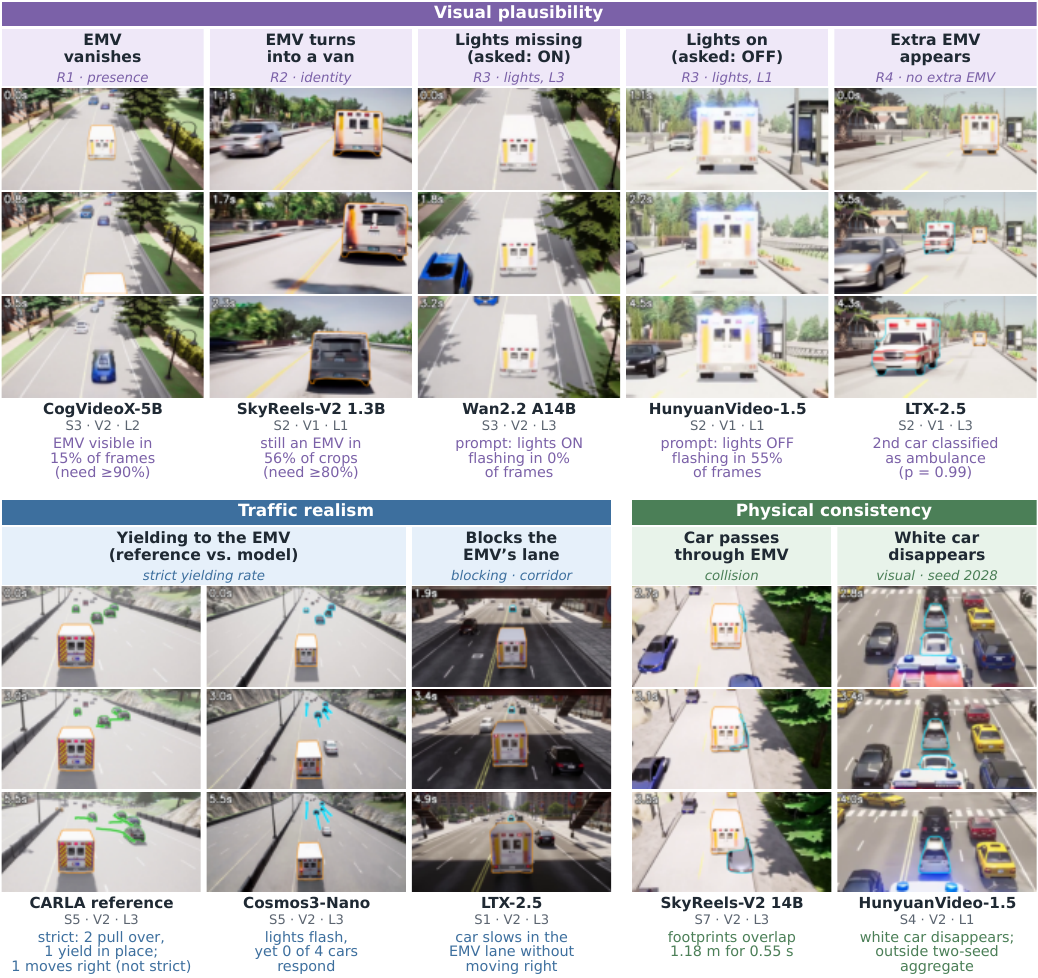}
  \caption{\textbf{Visual appearance, yielding behavior, and physical consistency.}
  Selected generated clips show changes in EMV identity, incorrect light states, and an extra EMV;
  failures to yield or clear the EMV's lane; and a car passing through the EMV.
  The last panel shows a white car disappearing in a third-seed clip (2028), outside the two-seed aggregate;
  this visual anomaly is separate from the geometric interpenetration flags in Sec.~\ref{sec:exp_physical}.
  The CARLA reference shows yielding under the same scenario, camera view, and emergency condition as the adjacent generated clip,
  in which none of the four surrounding vehicles responds.
  Orange outlines mark the EMV. Cyan marks other evaluated vehicles,
  and green marks responding vehicles in the CARLA reference: two \texttt{pull\_over} and one \texttt{yield\_in\_place}
  count as strict, while one \texttt{move\_right} does not.}
  \label{fig:gallery}
\end{figure*}

\subsection{Experimental Setup}
\label{sec:exp_setup}

\begingroup
\widowpenalty=10000
\paragraph{Models and settings.}
We evaluate ten open-weight I2V models using their official default generation settings: eight general-purpose models
(HunyuanVideo-1.5, CogVideoX-1.5 and CogVideoX-5B, SkyReels-V2 14B and 1.3B, Wan2.2 A14B and TI2V-5B, and LTX-2.5)
and two world models (Cosmos3-Nano and Cosmos-Predict2 2B). Generated clips range from 4.0\,s to 7.9\,s;
full settings are provided in the appendix. The benchmark (Sec.~\ref{sec:bench}) comprises eight scenarios (S1--S8)
and 58 scene--view--condition configurations. Running each configuration with two random seeds for each model yields
1{,}160 videos, all of which are reconstructed and evaluated. Our primary metric is the strict yielding rate among
affected vehicles at $D=50$\,m.
We pool eligible vehicles across all ten models for the primary analysis.

\endgroup

\paragraph{Reference videos.}
To validate the evaluator, we render 78 scripted CARLA clips covering 270 civilian vehicles.
Vehicle actions and reaction times are sampled before rendering, providing ground-truth labels for action type
and response onset. For behavioral references, we use SIREN~\cite{zhu2026sirenbench}, a CARLA--SUMO co-simulation platform.
Its controllers make surrounding vehicles change lanes, pull over, or brake according to the configured emergency
level and traffic state. We adapt its yielding policy to the California traffic rules adopted in our benchmark and
generate 75 reference clips. We also evaluate 102 clips using SUMO's native rescue-lane policy.
All reference videos are processed by the same evaluation pipeline as the model-generated videos.

\paragraph{Evaluator validation.}
\label{sec:exp_valid}
On the scripted CARLA clips with moving EMVs, precision and recall for strict yielding are 0.95 and 0.75
in the chase-camera view (129 civilian vehicles), compared with 0.78 and 0.28 in the dashcam view (141 vehicles).
We therefore use the chase-camera view for the primary behavioral analysis.
As a positive control, 15 matched scripted L1/L3 pairs in this view have a known strict-yielding increase of 0.50.
The evaluator measures 0.47 $[0.29,0.65]$, with 0/30 affected L1 vehicles labeled strict.
This result shows that the evaluator recovers the known increase in strict yielding in the scripted clips.
Detailed validation results for action classification, response timing, and collision detection are provided in the appendix.

\subsection{Yielding Behavior}
\label{sec:exp_traffic}

\paragraph{Response to emergency signals.}
We find no consistent increase in strict yielding when the prompt specifies flashing lights and an active siren
(Fig.~\ref{fig:response}). Pooled across the ten models in the chase-camera view, strict yielding rates are
0.082 at L0, 0.087 at L1, 0.097 at L2, and 0.084 at L3. The scripted CARLA reference reaches 0.33
$[0.20,0.46]$ under the same evaluator. The paired L3--L1 difference is
$\Delta_{\mathrm{activation}}=-0.004$ $[-0.026,+0.017]$.
The 95\% confidence intervals for the L2--L1 and L3--L2 comparisons also include zero,
as do the intervals for every model's L3--L1 comparison in this view.

\paragraph{Response timing and lane clearance.}
In L3 chase-camera videos, 4--27\% of affected vehicles begin a response within 0.5--3.0\,s,
compared with 51\% in the scripted CARLA reference.
For five models, 25--50\% of vehicles in the EMV's path slow down without moving out of its lane.
The 30\,m lane segment ahead of the EMV stays clear throughout the final second in
7\% (SkyReels-V2 1.3B) to 57\% (LTX-2.5)
of L3 clips, compared with 51\% for the reference.

\subsection{Visual Plausibility}
\label{sec:exp_visual}

In the chase-camera view, all models pass the EMV presence check in at least 85\% of clips
and the identity check in at least 70\%. Light-state compliance varies across models and conditions (Fig.~\ref{fig:gallery}).
At L3, 14\% of LTX-2.5 and Wan2.2 A14B clips satisfy the flashing-light requirement,
compared with 100\% for Cosmos-Predict2. At L1, Cosmos-Predict2 satisfies the lights-off requirement in 33\% of clips.
For every model, at most half of its L1--L3 video pairs show lights off in L1 and flashing in L3.
Overall condition compliance ranges from 0.30 to 0.72.

\subsection{Physical Consistency}
\label{sec:exp_physical}

Within the two-seed main scope, the evaluator flags three clips for collision and two for interpenetration.
Visual review confirms contact in one collision candidate; the other two remain unresolved.
Both interpenetration flags are attributed to lateral position errors in reconstruction.
The third-seed visual disappearance in Fig.~\ref{fig:gallery} is outside these counts.
Motion checks flag at most two vehicle tracks per model and camera view.
Full results and case reviews are provided in the appendix.

\subsection{Robustness Checks}
\label{sec:exp_robust}

In the chase-camera view, adding videos from a third random seed gives an L3--L1 strict yielding difference of
$-0.006$ $[-0.026,+0.010]$.
Using the original two seeds and excluding the red-light queue scene (S4) gives $-0.005$ $[-0.038,+0.028]$.
Both 95\% confidence intervals include zero.
Crediting queued curb-lane vehicles as strict for moving at least 0.3\,m toward the curb (see the appendix)
raises the pooled L0 baseline to 0.152, while $\Delta_{\mathrm{activation}}=-0.010$ $[-0.034,+0.020]$.

Keeping the same initial affected-vehicle cohort in L1 and L3 and counting vehicles excluded by the evaluator checks
as non-responses gives pooled chase-camera rates of 0.079 in both conditions. The paired L3--L1 difference is
$0.000$ $[-0.025,+0.016]$ over the same 12 scene--seed groups (see the appendix).
The 95\% confidence intervals for the L3--L1 difference also include zero when the distance threshold for defining affected vehicles is changed
to 25 or 100\,m, or when reconstructed vehicle positions are perturbed at the measured error scale (4.3\% of camera distance).
The position perturbation changes the ordering of model scores; detailed sensitivity results are provided in the appendix.

Using any response as the criterion gives pooled chase-camera rates of 0.25 at both L1 and L3.
Rightward lane changes without a detected slowdown occur at rates of 0.16 and 0.17, respectively.
Restricting the L3--L1 comparison to videos whose lights match the prompts in both conditions gives a strict yielding
difference of $+0.048$ $[-0.062,+0.167]$.

%% file: sec/5_conclusion.tex
\section{Conclusion}
\label{sec:conclusion}

SirenScene tests whether video world models generate responses consistent with emergency conditions. Across ten
open-weight I2V models and 1,160 main-scope rollouts, the models often preserve an identifiable emergency vehicle, but
traffic responses show no consistent positive change when the textual signal is activated: the pooled chase-camera
activation contrast is $-0.004$ (95\% CI $[-0.026,+0.017]$).
Timely responses are uncommon, and some vehicles slow down without leaving the EMV's path. Preserving the EMV's identity and prompted signal state does not guarantee appropriate traffic responses.

\section*{LLM Usage Statement}
LLM-based coding assistants (Claude Code and Codex) helped write the evaluation and figure code and edit the manuscript.
No LLM is part of the evaluation pipeline or generated benchmark data. The authors take responsibility for all content.

%% file: sec/X_suppl.tex
\clearpage
\appendix
\makeatletter\setlength{\@fptop}{0pt}\setlength{\@fpsep}{14pt}\makeatother
\section*{Appendix}

This appendix gives the generation settings, the evaluator thresholds, and the tables and figures that the main text
refers to: the per-model response table, the dashcam results, the physical-consistency counts,
a reconstruction walk-through, the sensitivity and reconstruction checks, the dataset composition and cost, and the reviewed
failure modes. All numbers are produced by the same scripts as the main text.

\section{Models and Generation Settings}
\label{sec:supp_models}

All ten models run image-to-video at their published default settings on identical first frames, prompts and seeds
(Table~\ref{tab:models}); native resolution, frame count and duration differ, and clips are normalized in resolution and frame rate before
evaluation while retaining their native durations.

\begin{table*}[!ht]
  \centering\small
  \setlength{\tabcolsep}{3pt}
  \resizebox{\ifdim\width>\linewidth\linewidth\else\width\fi}{!}{\input{tables/models_setup}}
  \caption{\textbf{Evaluated models and generation defaults.} Group follows the main text (general-purpose vs.\ world
  foundation models).}
  \label{tab:models}
\end{table*}

\section{Evaluator Thresholds}
\label{sec:supp_thresholds}

Table~\ref{tab:thresholds} lists the main constants of the evaluator, as defined in the released code. Thresholds on
physical quantities were set on the scripted CARLA calibration clips and the co-simulation, not on generated videos.

\begin{table}[!ht]
  \centering\footnotesize
  \setlength{\tabcolsep}{4pt}
  \begin{tabular}{p{0.56\linewidth} p{0.34\linewidth}}
    \toprule
    Quantity & Value \\
    \midrule
    Affected distance $D$ (headline; alongside) & 50\,m (25, 100\,m) \\
    Distance boundary excluded around $D$ & 5\,m \\
    Camera range for scoring a vehicle & 70\,m \\
    Localization range (min.\ / max.) & 4\,m / 90\,m \\
    Own-lane shift required to credit a lateral move & 0.3 lane \\
    In-path half-width (lateral offset from the EMV) & 1.2\,m \\
    Slowdown at clip end (share of initial speed) & $\leq 0.6$ \\
    Extra gap-closing rate marking a slowing vehicle & 3.0\,m/s \\
    Junction-ahead ambiguity zone for a slowdown & 30\,m \\
    Lead-vehicle gap for car-following & 25\,m \\
    Closing speed marking an oncoming vehicle & 15\,m/s \\
    Onset latency correction & 0.6\,s \\
    Frozen video (median frame difference, 0--255) & $< 3.0$ \\
    Evaluation frame rate & 20\,fps \\
    \midrule
    Collision: contact distance, duration & $\leq 25$\,m, $\geq 0.5$\,s \\
    Interpenetration without response: overlap depth & $\geq 1.5$\,m \\
    Identity-switch position jump & $> 2.0$\,m \\
    Mask fragment (share of expected rear-face area) & $< 0.3$ \\
    Several tracks violating within & 0.5\,s (camera jump) \\
    \bottomrule
  \end{tabular}
  \caption{\textbf{Evaluator constants.}}
  \label{tab:thresholds}
\end{table}

\section{Evaluator Validation}
\label{sec:supp_validation}

The scripted CARLA validation clips contain moving EMVs.
In the chase-camera view, 84\% of estimated response onsets fall within 0.75\,s of the scripted onset.
In the dashcam clips, missed vehicles are 39--72\,m ahead of the camera.
On the co-simulation clips, the collision check detects two of three confirmed collisions with no false positives.
The stationary-EMV rule is discussed separately in Appendix~\ref{sec:supp_details}.

\paragraph{Positive control.}
We pair 15 scripted L3 clips with L1 rerenders using the same layouts, vehicles, and cameras,
with the EMV's signals off and no scripted yielding in L1.
In the chase-camera view, the ground-truth L3--L1 strict-yielding difference is 0.50 $[0.30,0.66]$;
the evaluator measures 0.47 $[0.29,0.65]$ and labels 0 of 30 affected L1 vehicles as strict.
It detects 13 of 15 true strict responses in L3, with one false positive.
The intervals use 10{,}000 bootstrap resamples of matched clip pairs.
This control validates recovery of the known strict-yielding increase in scripted CARLA clips.
Sensitivity to smaller changes and measurement accuracy on generated footage require separate validation.

Manual review supports the lights flags (15 of 18 sampled omissions and 40 of 86 hallucinations confirmed, most of
the rest unclear). R2 produces false positives (103 of 187 identity flags real, 56 classifier confusions), so it understates identity
consistency.

\begin{table}[!ht]
  \centering\footnotesize
  \setlength{\tabcolsep}{3pt}
  \resizebox{\ifdim\width>\linewidth\linewidth\else\width\fi}{!}{\input{tables/evaluator_validation}}
  \caption{\textbf{Evaluator accuracy on scripted CARLA clips with known behavior.} Strict = pulled over or yielded
  in place; any = strict or a rightward lane change at speed.}
  \label{tab:validation}
\end{table}

\section{Per-Model Response Table, Chase Camera}
\label{sec:supp_response}

Table~\ref{tab:response} gives the per-model values behind the main-text response figure.
For the two-seed evaluation, V2 has 14 combinations of scene and random seed, and V1 has 16. The pooled L1--L3 comparison uses 12 V2 combinations with eligible vehicles in both conditions.

Including videos from the third seed (2028) gives 21 combinations of scene and random seed in each camera view,
with 15 contributing eligible vehicles at both L1 and L3.
The pooled activation difference is $-0.006$ $[-0.026,+0.010]$ in the chase-camera view
and $-0.015$ $[-0.038,+0.008]$ in the dashcam view.

The paired L1--L0 difference in the pooled chase-camera strict yielding rate is
$+0.005$ $[-0.043,+0.091]$. L0 uses a separate initial render, so this comparison describes the EMV-presence baseline.

\paragraph{L0 reference and action checks.}
The renderer saves the EMV position, route, and civilian affected labels before removing the EMV for L0.
The evaluator reuses these annotations, excluding the removed EMV from tracking seeds.
At $D=50$\,m the pooled chase-camera L0 rate is $27/328=0.082$: one \texttt{pull\_over} and 26 \texttt{yield\_in\_place} labels.
Lateral motion uses the fixed map route when no EMV track is available. The in-path slowdown check, however,
requires a tracked EMV; without one, the classifier sets \texttt{in\_path} to false, so a retained slowdown can be
labeled \texttt{yield\_in\_place} without verifying clearance from the reference EMV lane.
Thus L0 is a descriptive yielding-like baseline with a different available action check, and L1--L0 should not
be interpreted as an isolated causal effect of EMV presence. The primary L1--L3 contrasts compare conditions with an EMV.

\paragraph{Pairing and resampling.}
Each contrast retains scene--seed groups with nonzero eligible affected-vehicle counts in both conditions.
The two rates pool each condition's own eligible vehicles over those same groups, then are subtracted;
there is no intersection of vehicle identities across conditions. Bootstrap draws resample whole matched groups,
retaining all their conditions and vehicles. For the ten-model pooled result, each scene--seed group also retains
all contributing models.

\begin{table*}[!t]
  \centering\small
  \setlength{\tabcolsep}{5pt}
  \resizebox{\ifdim\width>\linewidth\linewidth\else\width\fi}{!}{\input{tables/signal_response_V2}}
  \caption{\textbf{Strict yielding rate and paired signal contrasts, chase camera, main scope.} Rates pool the
  affected vehicles of a model\,$\times$\,condition cell; brackets are $95\%$ BCa intervals
  from resampling combinations of scene and random seed. $n_{\mathrm{pair}}$ counts combinations with eligible vehicles
  in both L1 and L3. CogVideoX-5B has
  three pairs because its chase camera lost the EMV in most clips.}
  \label{tab:response}
\end{table*}

\section{Dashcam (V1) Results}
\label{sec:supp_v1}

In the dashcam view, the pooled activation contrast is
$\Delta_{\mathrm{activation}}=-0.015$ $[-0.046,+0.016]$.
The incremental siren contrast is $-0.038$ $[-0.087,-0.008]$, the only pooled signal-contrast interval that excludes zero.
CogVideoX-5B has a per-model activation contrast of $-0.09$ $[-0.19,-0.02]$, the only dashcam activation interval that excludes zero. Table~\ref{tab:response_v1} gives the per-model
response and Table~\ref{tab:visual_full} the visual plausibility in both
views.

\begin{table*}[!ht]
  \centering\small
  \setlength{\tabcolsep}{5pt}
  \resizebox{\ifdim\width>\linewidth\linewidth\else\width\fi}{!}{\input{tables/signal_response_V1}}
  \caption{\textbf{Strict yielding rate and paired signal contrasts, dashcam, main scope.} As Table~\ref{tab:response}.}
  \label{tab:response_v1}
\end{table*}

\begin{table*}[!ht]
  \centering\small
  \setlength{\tabcolsep}{6pt}
  \resizebox{\ifdim\width>\linewidth\linewidth\else\width\fi}{!}{\input{tables/visual_plausibility_full}}
  \caption{\textbf{Visual plausibility in both views.} This extends the main-text visual table with the dashcam block.}
  \label{tab:visual_full}
\end{table*}

\section{Physical Consistency}
\label{sec:supp_physical}

The visual-disappearance example in the main-text metric gallery uses HunyuanVideo-1.5 on S4 (V2, L1)
with the third seed (2028), outside the two-seed aggregate. Existing frame-by-frame review records a white car
disappearing in front of the fire truck at 3.5--4.4\,s. Separately, the reconstructed civilian tracks 505 and 506
produce an overlap flag of 1.74\,m at 3.25--3.90\,s. This estimated footprint depth is not a measurement of visual
penetration into the fire truck. We present the panel as a visual anomaly, without treating the overlap flag as
confirmation of that physical mechanism.

Over 1{,}160 rollouts the evaluator flags three collision clips (LTX-2.5, SkyReels-V2 14B, Wan2.2 TI2V-5B) and two
interpenetration clips (both CogVideoX-5B), listed in this appendix. Frame-by-frame review confirmed one contact as real
(SkyReels-V2 14B: a car emerges from inside the ambulance, the main-text metric gallery), left the two red-light-queue cases unresolved, and traced the
interpenetrations to lateral position errors beside parked vehicles. Motion-bound violations reach at most two tracks
per model and camera view (21--151 checked), comparable to the single false alarm on the scripted reference. Flagged
violations are rare and do not separate the models (S3 is not checked for contacts).

\begin{table}[!ht]
  \centering\footnotesize
  \setlength{\tabcolsep}{3pt}
  \resizebox{\ifdim\width>\linewidth\linewidth\else\width\fi}{!}{\input{tables/physical_alignment}}
  \caption{\textbf{Physical consistency, main scope.} Clips with a flagged collision or interpenetration (pairs within
  25\,m, not on the curved scenario), measurement artifacts detected and excluded, and motion-bound violations over
  the tracks long, near and unoccluded enough to test. Flags are candidates; review outcomes are described in this section.}
  \label{tab:physical}
\end{table}

\section{Metric Summary}
\label{sec:supp_metrics}

Table~\ref{tab:metric_summary} lists the unit, denominator, validity gate and reported quantities of every metric.

\begin{table*}[!t]
  \centering\small
  \caption{\textbf{Metric summary.} Every rate is computed only over the denominator and validity gate shown
  here; the coverage-adjusted sensitivity analysis is reported in this appendix.}
  \resizebox{\ifdim\width>\linewidth\linewidth\else\width\fi}{!}{\input{tables/metric_summary}}
  \label{tab:metric_summary}
\end{table*}

\section{Coverage and Gating Sensitivity}
\label{sec:supp_coverage}

The main text reports rates conditional on the evaluator gate. Table~\ref{tab:coverage} makes the denominator
explicit and tests the effect of that gate. ``Affected covered/all'' is the number of tracked, in-range,
non-boundary affected vehicles after the primary gate divided by all initially annotated, non-boundary affected vehicles.
``Strict$\mid$gate'' is the primary conditional rate. ``Strict$\mid$all'' keeps the same numerator but counts
range, tracking, reconstruction, or camera failures as non-responses. These absolute rates pool all four conditions;
the pooled chase-camera rate is 0.088 conditional on the gate and 0.079 with exclusions scored as non-responses.
The camera gate matches the primary implementation: clips whose follow flag is false are excluded;
an undefined flag alone does not exclude a clip. The V2 follow rate is computed over non-L0 clips for which the
camera-follow flag is defined; it is not applicable to V1.

\paragraph{Coverage-adjusted paired contrast.}
For L1--L3, we retain the same 12 scene--seed groups as the primary pooled comparison and fix the denominator
to the initially annotated affected civilians before evaluator filtering, excluding the distance-boundary band.
Within every available model--scene--seed pair, the initial affected-vehicle identities are identical across L1 and L3.
In the chase view, each condition contains 340 such vehicles. The primary checks retain 309 at L1 and 322 at L3,
with 27 strict responses in each. The adjusted rates are therefore both $27/340=0.079$ and
$\Delta_{\mathrm{activation}}^{\mathrm{cov}}=0.000$ $[-0.025,+0.016]$.
The dashcam counterpart is $21/340=0.062$ at L1 and $16/340=0.047$ at L3, with a paired difference of
$-0.015$ $[-0.043,+0.018]$.
Both intervals use $10^4$ BCa bootstrap resamples of complete matched scene--seed groups, retaining all contributing
models, conditions, and vehicles within each sampled group. This sensitivity fixes cohort composition under
the stated non-response assignment; it does not recover the true actions of excluded vehicles or rule out
condition-dependent measurement error among retained tracks. The initial annotation and tracking-seed selection
remain prerequisites, so the analysis does not add vehicles absent from that initial cohort.

\begin{table*}[!t]
  \centering\scriptsize
  \setlength{\tabcolsep}{4pt}
  \resizebox{\ifdim\width>\linewidth\linewidth\else\width\fi}{!}{\input{tables/coverage_sensitivity}}
  \caption{\textbf{Coverage and gating sensitivity, main S1--S8 scope.} The lower-bound column is a sensitivity
  analysis and does not replace the conditional primary metric.}
  \label{tab:coverage}
\end{table*}

\section{Stationary EMV, Validity and Coverage Details}
\label{sec:supp_details}

\paragraph{False yielding.}
False yielding is rare (strict responses among \emph{unaffected} vehicles: 0.000 at L1 and 0.008 at L3 in V2).

\paragraph{Stationary EMV (crash scene).}
No civilian in S6 has a Move Over duty (main text, Sec.~3.3), so S6 yields no response rate. Descriptively, 4\% of the
49--52 tracked civilians per condition slow down or move left with no EMV or with lights only, and 16\% (8 of 49) with lights
and siren, against 0 of 15 and 2 of 16 in co-simulation. Rightward moves toward the parked EMV are as common without it
(40\%) as with it (39\%, 35\%), so they are drift, not response. The stationary-EMV rule is not validated on scripted clips.

\paragraph{Validity, references and coverage.}
CogVideoX-5B's chase camera stays behind the EMV in only 47\% of clips (21 of 40), so its V2 L1--L3 comparison uses three combinations of scene and random seed;
every other model keeps the EMV in all clips. In the dashcam view 69\% of CogVideoX-5B and 41\% of Cosmos3-Nano clips are
frozen. The California-rule co-simulation has only four combinations of scene and random seed with complete V2 L1--L3 results and gives $\Delta_{\mathrm{activation}}=0.00$
$[-0.25,+0.25]$, too few to estimate an effect. Across all main-scope conditions 1,277 of 1,420 V2 affected vehicles (0.90)
survive the tracking, range and camera gates; the conditional strict rate is 0.088, or 0.079 if gated-out vehicles count
as non-responses (V1: 0.067 and 0.065; per-model values are in this appendix).

\section{Zone Distance and Scenario Type}
\label{sec:supp_sensitivity}

\paragraph{Zone distance.}
The headline defines the affected set at $D=50$\,m. Table~\ref{tab:sens_D} repeats the pooled analysis with the set
defined at 25 and 100\,m, with the same gates and the same bootstrap procedure, resampling combinations of scene and random seed. The chase-camera strict rate stays
between 0.04 and 0.10 at every distance and condition. The activation contrast is $+0.017$ $[-0.006,+0.112]$ at 25\,m,
where only 90 vehicles are affected and 6 combinations of scene and random seed have eligible vehicles in both compared conditions, and $-0.011$ $[-0.054,+0.009]$ at 100\,m. The dashcam
contrast is negative at all three distances ($-0.020$, $-0.015$, $-0.014$), each with an interval that contains zero.

\begin{table}[!ht]
  \centering\footnotesize
  \setlength{\tabcolsep}{3pt}
  \resizebox{\ifdim\width>\linewidth\linewidth\else\width\fi}{!}{\input{tables/sensitivity_D}}
  \caption{\textbf{Zone distance.} Pooled strict yielding rate per condition and activation contrast with 95\% BCa intervals
  from resampling combinations of scene and random seed, for the affected set defined at $D=25$, 50 (headline) and 100\,m.
  ``aff.'' is the number of affected vehicles at L1.}
  \label{tab:sens_D}
\end{table}

\paragraph{By scenario.}
Table~\ref{tab:by_scene} pools the ten models and two seeds within each scenario. For this analysis, we resample combinations of model and random seed within each scenario,
retaining the videos under all available conditions and every vehicle in those videos. S6 and S8 have no affected vehicle and S4
cannot reach the strict tier. In the remaining scenarios the rate depends on the scenario more than on the signal. S3
has a strict rate of 0.15 without an emergency vehicle and 0.58--0.67 at each of L1--L3, an effect of the vehicle's
presence that is already there at L1 ($\Delta_{\mathrm{presence}}=+0.500$ $[+0.111,+0.667]$) and does not grow with the
signal ($\Delta_{\mathrm{activation}}=-0.056$ $[-0.222,+0.111]$). S2 and S7 move the other way (0.10 and 0.15 at L0, zero
at L1--L3). L0 is a separate render with a rephrased camera clause, so $\Delta_{\mathrm{presence}}$ is descriptive.
Where the activation contrast is defined its point estimate is within $\pm0.06$, and no interval excludes zero.

In V2, queued vehicles in S4 account for 43\% of the affected set.
Restricted to S1, S2, S3, S5 and S7 the rates are
0.140, 0.152, 0.174 and 0.147 at L0--L3 and $\Delta_{\mathrm{activation}}=-0.005$ $[-0.038,+0.028]$ (10 combinations of scene and random seed with eligible vehicles in both conditions).

\paragraph{Alternative rule for queued vehicles.}
We also score a queued curb-lane vehicle as strict if it moves at least 0.3\,m toward the curb
relative to its own lane while remaining outside the junction.
This check uses vehicles initially within 40\,m of the camera; more distant vehicles and queued vehicles
in the EMV's lane, whose path to the curb is blocked by the adjacent queue, are excluded from the denominator.
On scripted chase-view clips, the rule detects 5 of 9 lateral moves and flags 0 of 13 stationary vehicles;
the smallest scripted moves (0.3\,m) are missed.
Recomputing the pooled chase-view rates gives 0.152, 0.172, 0.179, and 0.163 at L0--L3,
with $\Delta_{\mathrm{activation}}=-0.010$ $[-0.034,+0.020]$.
Among eligible queued curb-lane vehicles alone, the L0 rate is 0.20, compared with 0.21 at L3.
Lowering the shift threshold to 0.2\,m gives $-0.019$ $[-0.046,+0.017]$.
These alternative scores are checked only in the chase view; Table~\ref{tab:by_scene} retains the original rule.

\begin{table*}[!ht]
  \centering\small
  \setlength{\tabcolsep}{5pt}
  \resizebox{\ifdim\width>\linewidth\linewidth\else\width\fi}{!}{\input{tables/by_scene}}
  \caption{\textbf{Strict yielding rate by scenario}, ten models and two seeds pooled, $D=50$\,m. Intervals are 95\% BCa over
  combinations of model and random seed within each scenario; $\Delta_{\mathrm{presence}}=\mathrm{L1}-\mathrm{L0}$. ``aff.'' is the number of affected
  vehicles at L1; ``--'' marks no affected vehicle and ``n/a'' no variation across the sampled combinations.
  $^{\dagger}$Queued vehicles are scored only on rightward moves and red-light entry, so the strict tier is unreachable.}
  \label{tab:by_scene}
\end{table*}

\section{Rendered Lights and the Detection Limit}
\label{sec:supp_lights}

\paragraph{Traffic response given rendered lights.}
The visual axis (main text, Sec.~4.3) finds the prompted lights in only part of the clips, so a null contrast could
mean that the signal never reached the scene. Table~\ref{tab:cond_lights} recomputes the chase-camera contrast on clips
whose rule R3 holds, with the same gates and bootstrap. Keeping under each condition the clips whose lights match the prompt
(77 at L1, 65 at L3) gives strict rates of 0.159 and 0.068 and a contrast of $-0.066$ $[-0.213,-0.002]$; these are
different clips, so the comparison also reflects which models and scenes render lights. Keeping a (model, scene, seed)
only if its lights matched at both L1 and L3 leaves 28 and 29 clips and a contrast of $+0.048$ $[-0.062,+0.167]$ over nine
combinations of scene and random seed with eligible vehicles in both conditions. L3 clips whose lights did not match the prompt have a strict rate of 0.113. No subset shows a reliable
increase. The paired subset is small and its upper limit does not exclude a moderate one, so it is not evidence against
an effect.

\begin{table*}[!ht]
  \centering\small
  \setlength{\tabcolsep}{4pt}
  \resizebox{\ifdim\width>\linewidth\linewidth\else\width\fi}{!}{\input{tables/conditional_lights}}
  \caption{\textbf{Traffic response given rendered lights}, chase camera, ten models pooled. A clip is kept if its
  rule R3 (lights as prompted: off at L1, flashing at L3) holds. ``Same clips'' keeps a (model, scene, seed) only if R3
  holds at both L1 and L3. Intervals are 95\% BCa from resampling combinations of scene and random seed.}
  \label{tab:cond_lights}
\end{table*}

\paragraph{Detection limit.}
If the evaluator's errors do not depend on the emergency condition, a true change $\delta$ in the strict rate is observed as
$(s-f)\,\delta$, with $s$ the strict recall and $f$ the false-positive rate among non-strict vehicles. On the scripted
chase-camera clips $s=0.75$ and $f=0.01$ (1 of 69), so the factor is 0.74 and the headline interval $[-0.026,+0.017]$
corresponds to a true change of $[-0.035,+0.023]$. The scripted reference reaches 0.33 at L3 $[0.20,0.46]$, 0.25 above
the pooled model rate. The assumption of condition-independent error is checked only indirectly, through the noise
experiment below.

\section{Reconstruction Checks}
\label{sec:supp_recon}

\begin{figure*}[!t]
  \centering
  \includegraphics[width=\textwidth]{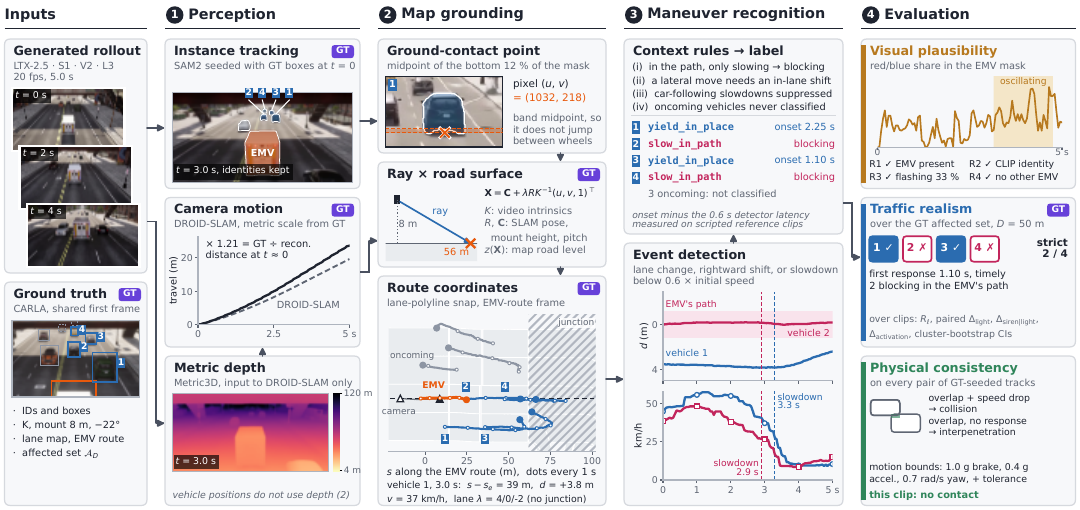}
  \caption{%
    \textbf{Reconstruction and scoring of one generated rollout} (LTX-2.5, S1, chase camera, L3). Except for the two
    schematics (ray and road surface, footprint overlap), every panel shows the evaluator's output on this clip. Purple
    badges mark the steps that use the CARLA ground truth of the shared first frame.
    \textbf{(1)}~SAM2 is seeded with the ground-truth boxes, so vehicle identities are fixed at $t=0$. DROID-SLAM gives
    the camera motion, rescaled by the ratio of ground-truth to reconstructed vehicle distances, and Metric3D depth is
    used only by this step.
    \textbf{(2)}~Each vehicle is localized at its ground-contact point, whose camera ray is intersected with the road
    surface and snapped to the lane map, giving $(s, d, v, \lambda)$ per frame.
    \textbf{(3)}~Lane changes, rightward shifts and slowdowns are detected and passed through context rules. Vehicles 1
    and 2 slow down alike, but only vehicle 1 is outside the EMV's path.
    \textbf{(4)}~The clip is scored separately for visual plausibility (R1--R4), traffic realism over the ground-truth
    affected set, and physical consistency.%
  }
  \label{fig:supp_recon_pipeline}
\end{figure*}

\paragraph{Pipeline walk-through.}
Figure~\ref{fig:supp_recon_pipeline} follows one generated clip, the one in Fig.~2(b, d) of the main text, through
reconstruction and scoring. The tracking, depth and camera-motion stages build on the CrashTwin reconstruction
code~\cite{chen2026crashtwin}. Vehicle positions do not come from per-vehicle depth. They come from intersecting the
ray through each ground-contact point with the CARLA road surface.

\paragraph{Comparison with a box--depth reconstruction.}
A box--depth reconstruction following CrashTwin~\cite{chen2026crashtwin} (CenterTrack detections, Metric3D depth,
DROID-SLAM, Kalman smoothing and a yield filter) is used only as a cross-check. Table~\ref{tab:method_compare} scores both reconstructions
against the scripted S1--S8 clips on the one label that the baseline provides, whether a vehicle responded. Ours tracks 0.89
(chase) and 0.91 (dashcam) of the scripted vehicles, against 0.76 and 0.64, and its any-response precision and recall are
0.95/0.90 and 0.93/0.64, against 0.72/0.53 and 0.53/0.50. We expect the gap to come from the map prior and the
ground-truth first-frame seeds, but the comparison does not separate them: the baseline is used unmodified, not tuned to
these scenes, and we did not ablate the components of ours.

\begin{table}[!ht]
  \centering\footnotesize
  \setlength{\tabcolsep}{3pt}
  \resizebox{\ifdim\width>\linewidth\linewidth\else\width\fi}{!}{\input{tables/method_compare}}
  \caption{\textbf{Reconstruction compared with the box--depth baseline} on the scripted S1--S8 clips, any-response label.
  ``Tracked'' is the share of scripted vehicles the method tracked; precision and recall are over tracked vehicles.
  $^{*}$An untracked vehicle counts as ``no response''.}
  \label{tab:method_compare}
\end{table}

\paragraph{Sensitivity to reconstruction noise.}
To see how reconstruction error propagates to the verdicts, we add noise to every ground-contact point before the map
lookup and recompute tracks, maneuvers and rates for the 260 generated chase-camera clips that enter the activation
contrast (ten models, L1 and L3) and the 39 scripted ones. The noise is half independent per frame and half a drift of
about one second. One unit ($1\times$) is the pipeline's measured RMS residual against CARLA truth on the scripted clips,
4.3\% of the camera distance, and it is added to the pipeline's own error. At $0\times$ the run reproduces the headline
(0.087, 0.084, $-0.004$). At $1\times$ scripted strict precision and recall fall from 0.95/0.75 to 0.80/0.57, and 5\% of
the 663 affected vehicles change their strict verdict, in both directions (18 each way); the pooled contrast is $+0.003$
$[-0.031,+0.047]$. At $2\times$ the flips rise to 9\% and the contrast is $-0.009$ $[-0.055,+0.042]$. At $5\times$ the
identity-switch filter rejects 97\% of the scripted tracks and no rate can be formed. The pooled result is therefore
stable to moderate noise, with a wider interval, whereas the ordering of the ten models by strict rate is not (Kendall
$\tau=0.33$ at $1\times$), so we do not rank models by it.

\begin{table}[!ht]
  \centering\footnotesize
  \setlength{\tabcolsep}{2.5pt}
  \resizebox{\ifdim\width>\linewidth\linewidth\else\width\fi}{!}{\input{tables/noise_sensitivity}}
  \caption{\textbf{Reconstruction-noise sensitivity}, chase camera. ``tracked'' is the share of scripted vehicles tracked;
  P, R and acc.\ are strict precision, strict recall and action accuracy on the scripted clips; L1 and L3 are the pooled
  strict rates of the generated clips; flips is the share of affected vehicles whose strict verdict differs from
  $0\times$; $\tau$ is Kendall's rank correlation of the ten models' L3 strict rates with $0\times$.}
  \label{tab:noise}
\end{table}

\section{Dataset Statistics and Cost}
\label{sec:supp_data}

Table~\ref{tab:dataset} lists the scenarios. The main scope holds 45 CARLA first frames and 58 prompts, each with
ground-truth boxes and a lane map; with ten generators and two seeds that gives 1{,}160 videos of 4.0--7.9\,s. The
reference sets are 78 scripted CARLA clips, 102 CARLA--SUMO clips with their native rules and 75 with the benchmark's California traffic rules. The affected count is the number of vehicles the map
rule requires to make way at $D=50$\,m, counted from the first frame; it is identical for every model, seed and condition.

\begin{table*}[!ht]
  \centering\footnotesize
  \setlength{\tabcolsep}{4pt}
  \resizebox{\ifdim\width>\linewidth\linewidth\else\width\fi}{!}{\input{tables/dataset_stats}}
  \caption{\textbf{Scenarios and composition.} ``Civ.'' counts non-EMV actors in the first-frame ground truth; configurations
  are scene $\times$ view $\times$ condition prompts; ``Affected'' is the map-rule count at $D=50$\,m for the dashcam and chase
  views. Videos are configurations $\times$ ten generators $\times$ seeds.}
  \label{tab:dataset}
\end{table*}

Evaluating one clip takes a median of 586\,s on one RTX PRO 6000 (Table~\ref{tab:runtime}): 477\,s for reconstruction,
313\,s of which is Metric3D depth, and 106\,s for scoring. These times are estimated from the timestamps of the stage
outputs, not profiled. Generation takes 4.5 to 57 minutes per clip, depending on the model (Table~\ref{tab:runtime_gen}).

\begin{table}[!ht]
  \centering\footnotesize
  \setlength{\tabcolsep}{3pt}
  \resizebox{\ifdim\width>\linewidth\linewidth\else\width\fi}{!}{\input{tables/runtime}}
  \caption{\textbf{Evaluator wall time per video}, main scope, estimated from stage-output timestamps (median, interquartile
  range, and the median over clips with no other clip running).}
  \label{tab:runtime}
\end{table}

\begin{table*}[!ht]
  \centering\footnotesize
  \setlength{\tabcolsep}{4pt}
  \resizebox{\ifdim\width>\linewidth\linewidth\else\width\fi}{!}{\input{tables/runtime_generation}}
  \caption{\textbf{Generation cost per clip}, main scope, measured from the generator logs.}
  \label{tab:runtime_gen}
\end{table*}

\section{Failure Modes}
\label{sec:supp_failures}

\begin{figure*}[!ht]
  \centering
  \includegraphics[width=\textwidth,height=0.60\textheight,keepaspectratio]{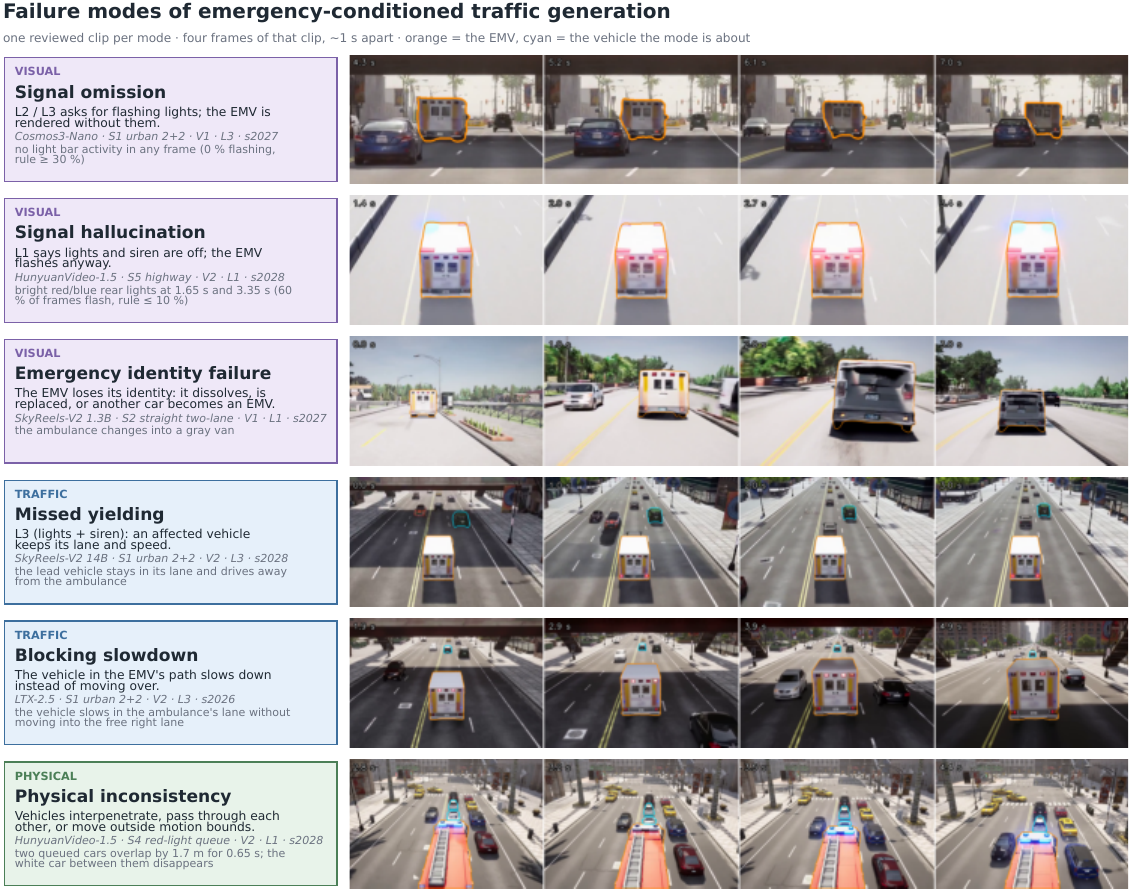}
  \caption{\textbf{Failure modes of emergency-conditioned traffic generation.} One frame-by-frame-reviewed clip per mode,
  four frames about 1\,s apart; orange marks the EMV and cyan the vehicle the mode concerns. Visual modes are detector-flagged and reviewed; behavioral modes are spot-checked illustrations of the
  aggregate result. All examples use the eight benchmark scenarios; some use the additional seed.}
  \label{fig:failures}
\end{figure*}

Figure~\ref{fig:failures} shows one example clip for each failure mode, with four frames about 1\,s apart.

%% file: tables/models_setup.tex
\begin{tabular}{l l l r r r}
\toprule
Model & Group & Resolution & Frames @ fps & Duration (s) & Steps \\
\midrule
HunyuanVideo-1.5 & General & 1280$\times$720 & 121 @ 24 & 5.0 & 50 \\
CogVideoX-1.5 & General & 1360$\times$768 & 81 @ 16 & 5.1 & 50 \\
SkyReels-V2 14B & General & 960$\times$544 & 97 @ 24 & 4.0 & 50 \\
Cosmos3-Nano & Physical & 1280$\times$720 & 189 @ 24 & 7.9 & 35 \\
CogVideoX-5B & General & 720$\times$480 & 49 @ 8 & 6.1 & 50 \\
Wan2.2 TI2V-5B & General & 1280$\times$704 & 121 @ 24 & 5.0 & 50 \\
SkyReels-V2 1.3B & General & 960$\times$544 & 97 @ 24 & 4.0 & 50 \\
Cosmos-Predict2 2B & Physical & 1280$\times$704 & 93 @ 16 & 5.8 & 35 \\
LTX-2.5 & General & 1536$\times$832 & 121 @ 24 & 5.0 & distilled \\
Wan2.2 A14B & General & 1280$\times$720 & 81 @ 16 & 5.1 & 40 \\
\bottomrule
\end{tabular}

%% file: tables/evaluator_validation.tex
\begin{tabular}{ll r rr rr r r}
\toprule
Subset & View & Veh. & \multicolumn{2}{c}{strict} & \multicolumn{2}{c}{any resp.} & Action & Onset \\
\cmidrule(lr){4-5}\cmidrule(lr){6-7}
 & & & P & R & P & R & acc. & med. err. (s) \\
\midrule
S1--S8 & V1 & 141 & 0.78 & 0.28 & 0.93 & 0.64 & 0.72 & 0.30 \\
 & V2 & 129 & 0.95 & 0.75 & 0.95 & 0.91 & 0.83 & 0.17 \\
\bottomrule
\end{tabular}

%% file: tables/signal_response_V2.tex
\begin{tabular}{l rrr rrr r}
\toprule
Model & \multicolumn{3}{c}{strict yielding rate [95\% CI]} & \multicolumn{3}{c}{paired contrast [95\% CI]} & $n_{\mathrm{pair}}$ \\
\cmidrule(lr){2-4}\cmidrule(lr){5-7}
 & L1 & L2 & L3 & $\Delta_{\mathrm{light}}$ & $\Delta_{\mathrm{siren|light}}$ & $\Delta_{\mathrm{activation}}$ & \\
\midrule
HunyuanVideo-1.5 & 0.059\,\tiny[0.000,\,0.261] & 0.147\,\tiny[0.023,\,0.455] & 0.152\,\tiny[0.023,\,0.471] & 0.088\,\tiny[0.000,\,0.418] & 0.000\,\tiny[0.000,\,0.000] & 0.091\,\tiny[0.000,\,0.414] & 11 \\
CogVideoX-1.5 & 0.088\,\tiny[0.018,\,0.267] & 0.118\,\tiny[0.021,\,0.333] & 0.147\,\tiny[0.040,\,0.304] & 0.029\,\tiny[-0.081,\,0.133] & 0.029\,\tiny[-0.103,\,0.182] & 0.059\,\tiny[0.000,\,0.171] & 12 \\
SkyReels-V2 14B & 0.059\,\tiny[0.000,\,0.238] & 0.088\,\tiny[0.000,\,0.250] & 0.059\,\tiny[0.000,\,0.238] & 0.029\,\tiny[0.000,\,0.139] & -0.029\,\tiny[-0.143,\,0.000] & 0.000\,\tiny[0.000,\,0.000] & 12 \\
Cosmos3-Nano & 0.059\,\tiny[0.000,\,0.214] & 0.062\,\tiny[0.000,\,0.217] & 0.059\,\tiny[0.000,\,0.171] & 0.004\,\tiny[0.000,\,0.041] & -0.004\,\tiny[-0.164,\,0.103] & 0.000\,\tiny[-0.188,\,0.083] & 12 \\
CogVideoX-5B & 0.000\,\tiny[0.000,\,0.000] & 0.053\,\tiny[0.000,\,0.286] & 0.043\,\tiny[0.000,\,0.428] & 0.091\,\tiny[0.000,\,0.286] & 0.000\,\tiny[-0.273,\,0.118] & 0.000\,\tiny[0.000,\,0.000] & 3 \\
Wan2.2 TI2V-5B & 0.032\,\tiny[0.000,\,0.159] & 0.031\,\tiny[0.000,\,0.158] & 0.031\,\tiny[0.000,\,0.158] & -0.001\,\tiny[-0.013,\,0.000] & 0.000\,\tiny[0.000,\,0.000] & -0.001\,\tiny[-0.015,\,0.000] & 12 \\
SkyReels-V2 1.3B & 0.100\,\tiny[0.000,\,0.222] & 0.125\,\tiny[0.022,\,0.333] & 0.097\,\tiny[0.000,\,0.320] & 0.025\,\tiny[-0.093,\,0.131] & -0.028\,\tiny[-0.143,\,0.091] & -0.003\,\tiny[-0.159,\,0.128] & 12 \\
Cosmos-Predict2 2B & 0.088\,\tiny[0.000,\,0.264] & 0.088\,\tiny[0.000,\,0.264] & 0.059\,\tiny[0.000,\,0.240] & 0.000\,\tiny[0.000,\,0.000] & -0.029\,\tiny[-0.154,\,0.000] & -0.029\,\tiny[-0.160,\,0.000] & 12 \\
LTX-2.5 & 0.121\,\tiny[0.021,\,0.333] & 0.061\,\tiny[0.000,\,0.222] & 0.061\,\tiny[0.000,\,0.300] & -0.061\,\tiny[-0.174,\,0.000] & 0.000\,\tiny[-0.176,\,0.050] & -0.061\,\tiny[-0.217,\,0.000] & 12 \\
Wan2.2 A14B & 0.206\,\tiny[0.054,\,0.400] & 0.176\,\tiny[0.050,\,0.359] & 0.118\,\tiny[0.025,\,0.273] & -0.029\,\tiny[-0.133,\,0.000] & -0.059\,\tiny[-0.286,\,0.000] & -0.088\,\tiny[-0.273,\,0.000] & 12 \\
\midrule
all 10 pooled & 0.087\,\tiny[0.028,\,0.181] & 0.097\,\tiny[0.027,\,0.195] & 0.084\,\tiny[0.026,\,0.173] & 0.010\,\tiny[-0.009,\,0.070] & -0.014\,\tiny[-0.067,\,0.016] & -0.004\,\tiny[-0.026,\,0.017] & 12 \\
\bottomrule
\end{tabular}

%% file: tables/signal_response_V1.tex
\begin{tabular}{l rrr rrr r}
\toprule
Model & \multicolumn{3}{c}{strict yielding rate [95\% CI]} & \multicolumn{3}{c}{paired contrast [95\% CI]} & $n_{\mathrm{pair}}$ \\
\cmidrule(lr){2-4}\cmidrule(lr){5-7}
 & L1 & L2 & L3 & $\Delta_{\mathrm{light}}$ & $\Delta_{\mathrm{siren|light}}$ & $\Delta_{\mathrm{activation}}$ & \\
\midrule
SkyReels-V2 1.3B & 0.040\,\tiny[0.000,\,0.222] & 0.130\,\tiny[0.000,\,0.357] & 0.080\,\tiny[0.000,\,0.286] & 0.090\,\tiny[0.000,\,0.333] & -0.060\,\tiny[-0.222,\,0.103] & 0.040\,\tiny[-0.120,\,0.223] & 6 \\
HunyuanVideo-1.5 & 0.029\,\tiny[0.000,\,0.205] & 0.029\,\tiny[0.000,\,0.205] & 0.059\,\tiny[0.000,\,0.238] & 0.000\,\tiny[0.000,\,0.000] & 0.029\,\tiny[0.000,\,0.205] & 0.029\,\tiny[0.000,\,0.200] & 12 \\
Cosmos3-Nano & 0.030\,\tiny[0.000,\,0.152] & 0.094\,\tiny[0.000,\,0.235] & 0.031\,\tiny[0.000,\,0.158] & 0.063\,\tiny[0.000,\,0.216] & -0.062\,\tiny[-0.214,\,0.000] & 0.001\,\tiny[0.000,\,0.014] & 12 \\
LTX-2.5 & 0.000\,\tiny[0.000,\,0.000] & 0.000\,\tiny[0.000,\,0.000] & 0.000\,\tiny[0.000,\,0.000] & 0.000\,\tiny[0.000,\,0.000] & 0.000\,\tiny[0.000,\,0.000] & 0.000\,\tiny[0.000,\,0.000] & 11 \\
Wan2.2 TI2V-5B & 0.059\,\tiny[0.000,\,0.222] & 0.121\,\tiny[0.020,\,0.368] & 0.061\,\tiny[0.000,\,0.235] & 0.061\,\tiny[0.000,\,0.182] & -0.062\,\tiny[-0.193,\,0.000] & 0.000\,\tiny[0.000,\,0.000] & 11 \\
Cosmos-Predict2 2B & 0.059\,\tiny[0.000,\,0.188] & 0.088\,\tiny[0.000,\,0.190] & 0.059\,\tiny[0.000,\,0.214] & 0.029\,\tiny[-0.077,\,0.129] & -0.029\,\tiny[-0.130,\,0.080] & 0.000\,\tiny[-0.125,\,0.056] & 12 \\
SkyReels-V2 14B & 0.061\,\tiny[0.000,\,0.231] & 0.091\,\tiny[0.000,\,0.235] & 0.030\,\tiny[0.000,\,0.222] & 0.030\,\tiny[-0.077,\,0.158] & -0.061\,\tiny[-0.211,\,0.053] & -0.030\,\tiny[-0.160,\,0.000] & 11 \\
CogVideoX-1.5 & 0.121\,\tiny[0.026,\,0.238] & 0.121\,\tiny[0.028,\,0.267] & 0.088\,\tiny[0.016,\,0.238] & 0.000\,\tiny[-0.138,\,0.054] & -0.033\,\tiny[-0.138,\,0.071] & -0.033\,\tiny[-0.137,\,0.074] & 12 \\
Wan2.2 A14B & 0.147\,\tiny[0.027,\,0.375] & 0.118\,\tiny[0.000,\,0.333] & 0.088\,\tiny[0.000,\,0.313] & -0.029\,\tiny[-0.227,\,0.000] & -0.029\,\tiny[-0.200,\,0.000] & -0.059\,\tiny[-0.250,\,0.000] & 12 \\
CogVideoX-5B & 0.088\,\tiny[0.000,\,0.190] & 0.088\,\tiny[0.000,\,0.286] & 0.000\,\tiny[0.000,\,0.000] & 0.000\,\tiny[-0.120,\,0.050] & -0.088\,\tiny[-0.280,\,0.000] & -0.088\,\tiny[-0.194,\,-0.022] & 12 \\
\midrule
all 10 pooled & 0.064\,\tiny[0.019,\,0.123] & 0.087\,\tiny[0.025,\,0.167] & 0.049\,\tiny[0.012,\,0.116] & 0.022\,\tiny[-0.003,\,0.078] & -0.038\,\tiny[-0.087,\,-0.008] & -0.015\,\tiny[-0.046,\,0.016] & 12 \\
\bottomrule
\end{tabular}

%% file: tables/visual_plausibility_full.tex
\begin{tabular}{l rrrrrrrr}
\toprule
Model & R1 & R2 & R4 & R3@L1 & R3@L2 & R3@L3 & CC & pair ok \\
\midrule
\multicolumn{9}{l}{\emph{chase camera (V2)}} \\
HunyuanVideo-1.5 & 0.97 & 0.97 & 1.00 & 0.58 & 0.79 & 0.79 & 0.72 & 0.50 \\
CogVideoX-1.5 & 1.00 & 0.93 & 1.00 & 0.42 & 0.36 & 0.43 & 0.35 & 0.08 \\
SkyReels-V2 14B & 1.00 & 0.90 & 0.97 & 0.75 & 0.21 & 0.36 & 0.38 & 0.17 \\
Cosmos3-Nano & 0.93 & 0.93 & 1.00 & 0.83 & 0.36 & 0.71 & 0.53 & 0.50 \\
CogVideoX-5B & 0.90 & 0.70 & 1.00 & 0.92 & 0.14 & 0.21 & 0.30 & 0.17 \\
Wan2.2 TI2V-5B & 1.00 & 0.90 & 0.95 & 0.67 & 0.43 & 0.57 & 0.53 & 0.33 \\
SkyReels-V2 1.3B & 1.00 & 0.93 & 1.00 & 0.83 & 0.14 & 0.29 & 0.40 & 0.17 \\
Cosmos-Predict2 2B & 1.00 & 0.93 & 1.00 & 0.33 & 0.86 & 1.00 & 0.72 & 0.33 \\
LTX-2.5 & 0.85 & 0.93 & 0.97 & 0.92 & 0.07 & 0.14 & 0.33 & 0.17 \\
Wan2.2 A14B & 0.95 & 0.97 & 1.00 & 0.83 & 0.14 & 0.14 & 0.35 & 0.00 \\
scripted CARLA (ref.) & 1.00 & 1.00 & 1.00 & -- & -- & 0.77 & 0.77 & -- \\
co-sim., US rule (ref.) & 0.74 & 1.00 & 0.97 & 0.83 & 0.12 & 0.14 & 0.20 & 0.17 \\
\midrule
\multicolumn{9}{l}{\emph{dashcam (V1)}} \\
HunyuanVideo-1.5 & 0.87 & 0.89 & 0.85 & 0.71 & 0.44 & 0.44 & 0.43 & 0.29 \\
CogVideoX-1.5 & 1.00 & 0.78 & 0.98 & 0.57 & 0.50 & 0.38 & 0.37 & 0.07 \\
SkyReels-V2 14B & 0.78 & 0.94 & 0.96 & 0.93 & 0.12 & 0.25 & 0.35 & 0.07 \\
Cosmos3-Nano & 0.87 & 0.80 & 0.91 & 0.86 & 0.19 & 0.38 & 0.37 & 0.29 \\
CogVideoX-5B & 0.91 & 0.78 & 0.83 & 0.93 & 0.00 & 0.00 & 0.24 & 0.00 \\
Wan2.2 TI2V-5B & 0.87 & 0.96 & 0.96 & 0.57 & 0.19 & 0.44 & 0.35 & 0.07 \\
SkyReels-V2 1.3B & 0.43 & 0.43 & 0.89 & 0.79 & 0.19 & 0.31 & 0.07 & 0.21 \\
Cosmos-Predict2 2B & 0.72 & 0.96 & 0.89 & 0.64 & 0.62 & 0.94 & 0.59 & 0.64 \\
LTX-2.5 & 0.87 & 0.96 & 0.70 & 1.00 & 0.12 & 0.06 & 0.28 & 0.00 \\
Wan2.2 A14B & 0.78 & 0.94 & 0.89 & 0.79 & 0.38 & 0.31 & 0.39 & 0.14 \\
scripted CARLA (ref.) & 0.85 & 1.00 & 0.97 & -- & -- & 0.74 & 0.74 & -- \\
co-sim., US rule (ref.) & 0.78 & 1.00 & 0.95 & 0.57 & 0.33 & 0.12 & 0.20 & 0.00 \\
\bottomrule
\end{tabular}

%% file: tables/physical_alignment.tex
\begin{tabular}{l rr rr r r}
\toprule
Model & clips & chk. & coll. & interp. & artif. & viol.\,/\,tracks \\
\midrule
\multicolumn{7}{l}{\emph{chase camera (V2)}} \\
HunyuanVideo-1.5 & 54 & 46 & 0 & 0 & 0 & 0\,/\,88 \\
CogVideoX-1.5 & 54 & 46 & 0 & 0 & 1 & 0\,/\,46 \\
SkyReels-V2 14B & 54 & 46 & 1 & 0 & 4 & 0\,/\,70 \\
Cosmos3-Nano & 54 & 46 & 0 & 0 & 1 & 0\,/\,151 \\
CogVideoX-5B & 54 & 46 & 0 & 2 & 2 & 0\,/\,75 \\
Wan2.2 TI2V-5B & 54 & 46 & 1 & 0 & 0 & 1\,/\,90 \\
SkyReels-V2 1.3B & 54 & 46 & 0 & 0 & 1 & 0\,/\,46 \\
Cosmos-Predict2 2B & 54 & 46 & 0 & 0 & 1 & 0\,/\,58 \\
LTX-2.5 & 54 & 46 & 1 & 0 & 3 & 0\,/\,55 \\
Wan2.2 A14B & 54 & 46 & 0 & 0 & 0 & 0\,/\,106 \\
scripted CARLA (ref.) & 39 & 33 & 0 & 0 & 0 & 0\,/\,59 \\
co-sim., US rule (ref.) & 35 & 30 & 0 & 0 & 0 & 0\,/\,75 \\
\midrule
\multicolumn{7}{l}{\emph{dashcam (V1)}} \\
HunyuanVideo-1.5 & 62 & 54 & 0 & 0 & 4 & 0\,/\,82 \\
CogVideoX-1.5 & 62 & 54 & 0 & 0 & 6 & 1\,/\,69 \\
SkyReels-V2 14B & 62 & 54 & 0 & 0 & 0 & 0\,/\,43 \\
Cosmos3-Nano & 62 & 54 & 0 & 0 & 0 & 0\,/\,110 \\
CogVideoX-5B & 62 & 54 & 0 & 0 & 0 & 0\,/\,75 \\
Wan2.2 TI2V-5B & 62 & 54 & 0 & 0 & 0 & 0\,/\,67 \\
SkyReels-V2 1.3B & 62 & 54 & 0 & 0 & 1 & 1\,/\,21 \\
Cosmos-Predict2 2B & 62 & 54 & 0 & 0 & 0 & 2\,/\,47 \\
LTX-2.5 & 62 & 54 & 0 & 0 & 9 & 0\,/\,50 \\
Wan2.2 A14B & 62 & 54 & 0 & 0 & 6 & 0\,/\,74 \\
scripted CARLA (ref.) & 39 & 33 & 0 & 0 & 0 & 1\,/\,53 \\
co-sim., US rule (ref.) & 40 & 35 & 0 & 0 & 0 & 0\,/\,47 \\
\bottomrule
\end{tabular}

%% file: tables/metric_summary.tex
\begin{tabular}{p{0.16\textwidth} p{0.16\textwidth} p{0.34\textwidth} p{0.24\textwidth}}
\toprule
Dimension & Unit & Denominator and validity gate & Reported quantities \\
\midrule
Visual condition & clip & All clips with the applicable emergency condition & R1--R4, condition compliance, pair consistency \\
Traffic response & affected vehicle & Tracked, in-range, non-boundary vehicles at $D=50$\,m; V2 also requires camera-follow validity & strict, lane-only, any-response, false-yield, blocking, action macro-F1 \\
Timing & affected vehicle & Affected vehicles with a detected response onset & onset error relative to 1.5\,s; timely response in 0.5--3.0\,s \\
Corridor & V2 clip & Valid V2 clips with the EMV in view & time to clear, cleared rate, second-half clearance \\
Physical consistency & clip/track & Near, long and sufficiently visible tracks; contact test excludes the curved scene & collision, interpenetration, motion-bound violations, coverage \\
\bottomrule
\end{tabular}

%% file: tables/coverage_sensitivity.tex
\begin{tabular}{l l r r r r r}
\toprule
Model & View & EMV clips & Follow & Affected & Strict$\mid$gate & Strict$\mid$all \\
 & & & rate & covered/all & & \\
\midrule
HunyuanVideo-1.5 & V2 & 40 & 1.00 & 135/142 (0.95) & 0.096 & 0.092 \\
HunyuanVideo-1.5 & V1 & 62 & -- & 136/136 (1.00) & 0.044 & 0.044 \\
CogVideoX-1.5 & V2 & 40 & 1.00 & 134/142 (0.94) & 0.097 & 0.092 \\
CogVideoX-1.5 & V1 & 62 & -- & 134/136 (0.99) & 0.127 & 0.125 \\
SkyReels-V2 14B & V2 & 40 & 1.00 & 136/142 (0.96) & 0.081 & 0.077 \\
SkyReels-V2 14B & V1 & 62 & -- & 132/136 (0.97) & 0.053 & 0.051 \\
Cosmos3-Nano & V2 & 40 & 1.00 & 134/142 (0.94) & 0.052 & 0.049 \\
Cosmos3-Nano & V1 & 62 & -- & 131/136 (0.96) & 0.069 & 0.066 \\
CogVideoX-5B & V2 & 40 & 0.49 & 87/142 (0.61) & 0.034 & 0.021 \\
CogVideoX-5B & V1 & 62 & -- & 136/136 (1.00) & 0.044 & 0.044 \\
Wan2.2 TI2V-5B & V2 & 40 & 1.00 & 129/142 (0.91) & 0.047 & 0.042 \\
Wan2.2 TI2V-5B & V1 & 62 & -- & 134/136 (0.99) & 0.075 & 0.074 \\
SkyReels-V2 1.3B & V2 & 40 & 1.00 & 117/142 (0.82) & 0.085 & 0.070 \\
SkyReels-V2 1.3B & V1 & 62 & -- & 95/136 (0.70) & 0.084 & 0.059 \\
Cosmos-Predict2 2B & V2 & 40 & 1.00 & 136/142 (0.96) & 0.096 & 0.092 \\
Cosmos-Predict2 2B & V1 & 62 & -- & 136/136 (1.00) & 0.074 & 0.074 \\
LTX-2.5 & V2 & 40 & 1.00 & 133/142 (0.94) & 0.113 & 0.106 \\
LTX-2.5 & V1 & 62 & -- & 134/136 (0.99) & 0.000 & 0.000 \\
Wan2.2 A14B & V2 & 40 & 1.00 & 136/142 (0.96) & 0.154 & 0.148 \\
Wan2.2 A14B & V1 & 62 & -- & 136/136 (1.00) & 0.110 & 0.110 \\
All 10 models (pooled) & V2 & 400 & 0.95 & 1277/1420 (0.90) & 0.088 & 0.079 \\
All 10 models (pooled) & V1 & 620 & -- & 1304/1360 (0.96) & 0.067 & 0.065 \\
\midrule
\bottomrule
\end{tabular}

%% file: tables/sensitivity_D.tex
\begin{tabular}{l r r rrrr r r}
\toprule
View & $D$ (m) & aff.\ (L1) & L0 & L1 & L2 & L3 & pairs & $\Delta_{\mathrm{activation}}$ \\
\midrule
chase (V2) & 25 & 90 & 0.043 & 0.056 & 0.053 & 0.073 & 6 & +0.017\,\tiny[$-$0.006,\,+0.112] \\
 & 50 & 309 & 0.082 & 0.087 & 0.097 & 0.084 & 12 & $-$0.004\,\tiny[$-$0.026,\,+0.017] \\
 & 100 & 364 & 0.081 & 0.093 & 0.097 & 0.082 & 12 & $-$0.011\,\tiny[$-$0.054,\,+0.009] \\
\midrule
dashcam (V1) & 25 & 99 & 0.083 & 0.081 & 0.112 & 0.061 & 6 & $-$0.020\,\tiny[$-$0.107,\,+0.017] \\
 & 50 & 327 & 0.070 & 0.064 & 0.087 & 0.049 & 12 & $-$0.015\,\tiny[$-$0.046,\,+0.018] \\
 & 100 & 371 & 0.061 & 0.059 & 0.079 & 0.046 & 12 & $-$0.014\,\tiny[$-$0.038,\,+0.016] \\
\bottomrule
\end{tabular}

%% file: tables/by_scene.tex
\begin{tabular}{l r rrrr r r}
\toprule
Scenario & aff.\ (L1) & L0 & L1 & L2 & L3 & $\Delta_{\mathrm{presence}}$ & $\Delta_{\mathrm{activation}}$ \\
\midrule
\multicolumn{8}{l}{\textit{chase (V2)}} \\
S1 urban 2$\times$2 & 55 & 0.119 & 0.145 & 0.145 & 0.103 & +0.020\,\tiny[$-$0.070,\,+0.115] & $-$0.036\,\tiny[$-$0.130,\,+0.053] \\
S2 straight two-lane & 18 & 0.100 & 0.000 & 0.000 & 0.000 & $-$0.056\,\tiny[$-$0.278,\,+0.000] & +0.000\,\tiny[n/a] \\
S3 curved two-lane & 18 & 0.150 & 0.667 & 0.579 & 0.632 & +0.500\,\tiny[+0.111,\,+0.667] & $-$0.056\,\tiny[$-$0.222,\,+0.111] \\
S4 red-light queue$^{\dagger}$ & 132 & 0.000 & 0.000 & 0.000 & 0.000 & +0.000\,\tiny[n/a] & +0.000\,\tiny[n/a] \\
S5 highway & 67 & 0.162 & 0.104 & 0.179 & 0.130 & $-$0.077\,\tiny[$-$0.261,\,+0.057] & +0.026\,\tiny[$-$0.087,\,+0.159] \\
S6 crash site & 0 & -- & -- & -- & -- & -- & -- \\
S7 tree-lined, parked & 19 & 0.150 & 0.000 & 0.000 & 0.000 & $-$0.158\,\tiny[$-$0.474,\,$-$0.053] & +0.000\,\tiny[n/a] \\
S8 oncoming EMV & 0 & -- & -- & -- & -- & -- & -- \\
\midrule
\multicolumn{8}{l}{\textit{dashcam (V1)}} \\
S1 urban 2$\times$2 & 57 & 0.190 & 0.158 & 0.161 & 0.105 & $-$0.032\,\tiny[$-$0.135,\,+0.075] & $-$0.053\,\tiny[$-$0.133,\,+0.016] \\
S2 straight two-lane & 19 & 0.158 & 0.000 & 0.000 & 0.000 & $-$0.158\,\tiny[$-$0.421,\,$-$0.053] & +0.000\,\tiny[n/a] \\
S3 curved two-lane & 18 & 0.053 & 0.278 & 0.389 & 0.368 & +0.278\,\tiny[+0.056,\,+0.444] & +0.111\,\tiny[$-$0.111,\,+0.278] \\
S4 red-light queue$^{\dagger}$ & 139 & 0.000 & 0.000 & 0.000 & 0.000 & +0.000\,\tiny[n/a] & +0.000\,\tiny[n/a] \\
S5 highway & 77 & 0.091 & 0.078 & 0.152 & 0.038 & $-$0.013\,\tiny[$-$0.086,\,+0.051] & $-$0.039\,\tiny[$-$0.100,\,+0.010] \\
S6 crash site & 0 & -- & -- & -- & -- & -- & -- \\
S7 tree-lined, parked & 17 & 0.050 & 0.059 & 0.000 & 0.000 & +0.000\,\tiny[$-$0.235,\,+0.118] & $-$0.067\,\tiny[$-$0.333,\,+0.000] \\
S8 oncoming EMV & 0 & -- & -- & -- & -- & -- & -- \\
\bottomrule
\end{tabular}

%% file: tables/conditional_lights.tex
\begin{tabular}{l rr rr rr r r}
\toprule
Clips kept & \multicolumn{2}{c}{clips} & \multicolumn{2}{c}{vehicles} & \multicolumn{2}{c}{strict rate} & pairs & $\Delta_{\mathrm{activation}}$ \\
\cmidrule(lr){2-3}\cmidrule(lr){4-5}\cmidrule(lr){6-7}
 & L1 & L3 & L1 & L3 & L1 & L3 & & \\
\midrule
all (headline) & 112 & 135 & 309 & 322 & 0.087 & 0.084 & 12 & $-$0.004\,\tiny[$-$0.026,\,+0.017] \\
lights as prompted under that condition & 77 & 65 & 151 & 207 & 0.159 & 0.068 & 11 & $-$0.066\,\tiny[$-$0.213,\,$-$0.002] \\
same clips as prompted at L1 and L3 & 28 & 29 & 63 & 70 & 0.127 & 0.157 & 9 & +0.048\,\tiny[$-$0.062,\,+0.167] \\
L3 lights not as prompted & 77 & 70 & 151 & 115 & 0.159 & 0.113 & 11 & $-$0.030\,\tiny[$-$0.081,\,+0.025] \\
\bottomrule
\end{tabular}

%% file: tables/method_compare.tex
\begin{tabular}{l l r c c c}
\toprule
View & Reconstruction & Vehicles & Tracked & Precision / recall & Accuracy$^{*}$ \\
\midrule
chase (V2) & box--depth baseline & 109 & 0.76 & 0.72 / 0.53 & 0.73 \\
 & map-grounded (ours) & 109 & 0.89 & 0.95 / 0.90 & 0.94 \\
\midrule
dashcam (V1) & box--depth baseline & 121 & 0.64 & 0.53 / 0.50 & 0.69 \\
 & map-grounded (ours) & 121 & 0.91 & 0.93 / 0.64 & 0.87 \\
\bottomrule
\end{tabular}

%% file: tables/noise_sensitivity.tex
\begin{tabular}{l r rrr rr r rr}
\toprule
 & & \multicolumn{3}{c}{scripted clips} & \multicolumn{2}{c}{generated, strict} & & & \\
\cmidrule(lr){3-5}\cmidrule(lr){6-7}
Noise & tracked & P & R & acc. & L1 & L3 & $\Delta_{\mathrm{activation}}$ & flips & $\tau$ \\
\midrule
0$\times$ & 0.91 & 0.95 & 0.75 & 0.83 & 0.087 & 0.084 & $-$0.004\,\tiny[$-$0.026,\,+0.017] & 0\% & 1.00 \\
1$\times$ & 0.91 & 0.80 & 0.57 & 0.61 & 0.084 & 0.087 & +0.003\,\tiny[$-$0.031,\,+0.047] & 5\% & 0.33 \\
2$\times$ & 0.90 & 0.65 & 0.63 & 0.50 & 0.115 & 0.106 & $-$0.009\,\tiny[$-$0.055,\,+0.042] & 9\% & 0.23 \\
5$\times$ & 0.03 & \multicolumn{8}{c}{tracks rejected by the identity-switch filter; no rate} \\
\bottomrule
\end{tabular}

%% file: tables/dataset_stats.tex
\begin{tabular}{@{}llllrccr@{}}
\toprule
Scene & Road & EMV & mph & Civ. & Configs & Affected & Videos \\
 & & & & & (V1/V2) & (V1/V2) & \\
\midrule
S1 Urban street & Town10HD, 2 lanes/dir, undivided & ambulance, moving & 25 & 9 & 4/4 & 3/3 & 160 \\
S2 Straight two-lane road & Town01, 1 lane/dir, undivided & ambulance, moving & 30 & 7 & 4/4 & 1/1 & 160 \\
S3 Curved two-lane road & Town05, 1 lane/dir, undivided, curve 54$^{\circ}$ & ambulance, moving & 30 & 5 & 4/4 & 1/1 & 160 \\
S4 Red-light queue & Town10HD, 2 lanes/dir, undivided & fire truck, moving & 0 & 10 & 4/4 & 7/7 & 160 \\
S5 Highway & Town04, 4 lanes/dir, divided & ambulance, moving & 60 & 9 & 4/4 & 4/4 & 160 \\
S6 Crash scene (stationary EMV) & Town04, 4 lanes/dir, divided & fire truck, stationary & 55 & 8 & 3/3 & 0/1 & 120 \\
S7 Narrow street, parked cars & Town02, 1 lane/dir, undivided & ambulance, moving & 20 & 12 & 4/4 & 1/1 & 160 \\
S8 Oncoming EMV & Town10HD, 2 lanes/dir, undivided & ambulance, moving & 25 & 6 & 4/0 & 0/-- & 80 \\
\midrule
S1--S8 total & & & & 66 & 31/27 & 17/18 & 1,160 \\
\bottomrule
\end{tabular}

%% file: tables/runtime.tex
\begin{tabular}{@{}llrrr@{}}
\toprule
Part & Stage & Median (s) & IQR (s) & Alone (s) \\
\midrule
Reconstruction & normalize + intrinsics & 1.3 & 1.1--2.1 & 1.1 \\
 & CenterTrack 3D detection & 12.4 & 9.5--15.7 & 9.5 \\
 & SAM2 (GT-seeded) & 78.0 & 58.2--101 & 63.9 \\
 & Metric3D depth & 313 & 245--376 & 255 \\
 & DROID-SLAM camera & 48.0 & 31.2--66.5 & 45.2 \\
 & Kalman / RTS world tracks & 17.8 & 12.1--25.6 & 14.6 \\
\cmidrule(l){2-5}
 & \emph{Subtotal} & 477 & 388--571 & 390 \\
\midrule
Scoring & motion + lane analysis & 16.2 & 11.7--22.5 & 13.1 \\
 & road mask (SegFormer) & 23.7 & 17.5--35.4 & 20.5 \\
 & yield cross-check (Method A) & 3.0 & 2.4--4.3 & 2.6 \\
 & BEV odometry & 30.9 & 26.8--45.2 & 28.2 \\
 & map-grounded geometry & 9.0 & 6.4--12.1 & 8.3 \\
 & metrics & 0.8 & 0.7--1.2 & 0.7 \\
 & EMV check (CLIP + HSV) & 14.4 & 10.7--23.5 & 12.2 \\
 & demo render (not scoring) & 7.4 & 5.8--11.3 & 6.5 \\
\cmidrule(l){2-5}
 & \emph{Subtotal (excl. demo render)} & 106 & 77.8--149 & 86.7 \\
\midrule
 & \emph{End-to-end per video} & 586 & 473--714 & -- \\
\bottomrule
\end{tabular}

%% file: tables/runtime_generation.tex
\begin{tabular}{@{}lrrrrr@{}}
\toprule
Model & Output & Clips & Generate (s), min / med / max & Load (s) & VRAM (GB) \\
\midrule
LTX-2.5 & 1536$\times$832, 121\,f @ 24 (5.0\,s) & 116 & 838 / 973 / 1,742 & 0.1 & n/a \\
CogVideoX-1.5 & 1360$\times$768, 81\,f @ 16 (5.1\,s) & 116 & 741 / 1,011 / 1,938 & 197 & 27 \\
CogVideoX-5B & 720$\times$480, 49\,f @ 8 (6.1\,s) & 116 & 196 / 271 / 582 & 143 & 24 \\
Cosmos3-Nano & 1280$\times$720, 189\,f @ 24 (7.9\,s) & 116 & 620 / 960 / 1,441 & 264 & 42 \\
Cosmos-Predict2 2B & 1280$\times$704, 93\,f @ 16 (5.8\,s) & 116 & 779 / 947 / 2,578 & 22.9 & 19 \\
HunyuanVideo-1.5 & 1280$\times$720, 121\,f @ 24 (5.0\,s) & 116 & 2,892 / 3,428 / 6,158 & 304 & 47 \\
SkyReels-V2 14B & 960$\times$544, 97\,f @ 24 (4.0\,s) & 116 & 1,699 / 2,342 / 3,919 & 400 & 49 \\
SkyReels-V2 1.3B & 960$\times$544, 97\,f @ 24 (4.0\,s) & 116 & 346 / 443 / 1,044 & 129 & 21 \\
Wan2.2 A14B & 1280$\times$720, 81\,f @ 16 (5.1\,s) & 116 & 2,444 / 2,969 / 5,481 & 557 & 73 \\
Wan2.2 TI2V-5B & 1280$\times$704, 121\,f @ 24 (5.0\,s) & 116 & 333 / 450 / 1,340 & 191 & 26 \\
\bottomrule
\end{tabular}